\pdfoutput=1
\documentclass[11pt]{article}
\usepackage[a4paper,margin=2.5cm]{geometry}
\usepackage{amsmath,amssymb,graphicx,booktabs}
\usepackage[hidelinks]{hyperref}
\usepackage[authoryear,round]{natbib}
\usepackage{setspace}

\title{Evaluation of post hoc explanations: fusing fidelity, concentration and robustness}
\author{Mehdi Borjkhani, PhD\thanks{Corresponding author. International Centre for Translational Eye Research (ICTER),
Institute of Physical Chemistry, Polish Academy of Sciences, Warsaw, Poland. Email: borjkhani@gmail.com.
ORCID: 0000-0003-0469-0902.}
\and Hadi Borjkhani\thanks{HTW Berlin -- University of Applied Sciences, Berlin, Germany.}
\and Paolo Giudici, PhD\thanks{Department of Economics and Management, University of Pavia, Pavia, Italy. ORCID: 0000-0002-4198-0127.}}
\date{}

\begin{document}
\maketitle

\begin{abstract}
Post hoc explanation methods are widely used to justify the decisions of machine-learning models, but they are usually
compared on a single criterion that needs no ground truth, such as robustness or concentration, and the method that
looks best on one criterion is often not the best on another. We propose a multi-criteria evaluation that measures
three criteria on one rank-based scale---fidelity to the true explanation, concentration (an explainability measure) and robustness, each expressed as the
area under a rank graduation curve (AURGA, AURGE and AURGR)---and, instead of fixing one weighting of them, compares all
weightings by a mean--variance efficient frontier, as in Markowitz portfolio theory. The proposal has three advantages:
the criteria can be combined because they share a common scale; the frontier shows, for any weighting a user may choose,
which methods are worth considering and which are dominated, and how the choice depends on the weights; and fidelity,
measured against a known truth, shows what the truth-free criteria actually reward. We apply the proposal to credit scoring, a
high-risk use of artificial intelligence. Simulated loan portfolios with
correlated predictors, look-alike features without effect, nonlinear effects and interactions provide exact
explanations; six models, from weight-of-evidence scorecards to gradient boosting and a neural network, are explained
with seven methods: interventional SHAP, conditional SHAP, KernelSHAP, LIME, permutation importance, Shapley--Lorenz
values and Rank Graduation Explainability (RGE). The three criteria are only weakly related (the Spearman
correlations range from $-0.13$ to 0.05), and the method that is best on one of them is also best on their equally weighted
combination in only 19--50\% of cases. Interventional SHAP is the most faithful method (AURGA 0.982) and is efficient
when fidelity weighs most; concentration favours the methods that place importance on few variables, whose
explanations are more concentrated than the true ones; LIME is the most robust method and is
efficient for 75\% of the 231 weightings; KernelSHAP is never efficient. These qualitative conclusions hold for noise of 0.2 to 5 standard deviations, although
the share of weightings at which LIME is efficient grows with the noise (from 39\% to 75\%). On public credit-card data, where only concentration and robustness can be measured, LIME and
Shapley--Lorenz values lead the frontier. 
\end{abstract}


\section{Introduction}
Post hoc explanation methods are now routinely used to justify the decisions of machine-learning models in
high-stakes settings, from medicine to finance, but there is no agreed way to tell which method explains a given model
best. We study this question in a setting where it carries legal weight and where, by simulation, the answer can be checked: credit
scoring. Lenders increasingly score applicants with machine-learning models such as gradient boosting and neural
networks, which usually rank borrowers better than the logistic scorecard \citep{lessmann2015}, but must still
explain each decision to the applicant, to model validators and to supervisors. The EU Artificial Intelligence
Act classifies creditworthiness assessment of natural persons as a high-risk use \citep{euaiact2024}, and US
lenders must state the specific principal reasons for adverse action \citep{regb}, a requirement that the Consumer
Financial Protection Bureau confirmed in 2022 to apply also to complex algorithms, in a circular withdrawn in 2025 \citep{cfpb2022}. The European Banking Authority has discussed the explainability of machine-learning
models for internal ratings \citep{eba2023}.
The usual answer is a post hoc explanation, such as a Shapley-value attribution \citep{lundberg2017}, which splits a borrower's score into
one contribution per characteristic; its use in credit risk management is well established
\citep{bussmann2021}. Yet on real portfolios no one knows the true drivers of default, so no one can check
whether these attributions are right. A model can rank borrowers well and still attribute its decisions to
the wrong characteristics, for example to a variable that is not a true driver.

Many post hoc explanation methods compete for this role, and the literature compares them mostly without a ground
truth, by inspecting examples or by checking how stable they are \citep{nauta2023,ballegeer2025}. This paper proposes a methodology to compare 
them with and without a known truth. For the former case, we simulate loan portfolios from a default process
that we specify ourselves, with correlated predictors, nonlinear effects and interactions, and compute, as a reference benchmark, the
Shapley attributions of the true process. We then fit six models that banks use or that are proposed as
transparent alternatives---a weight-of-evidence logistic scorecard with and without information-value screening, a
logistic regression on raw characteristics, a generalised additive model, gradient boosting and a neural
network---explain them with the methods used in practice, and grade the explanations against the truth. Because there are two defensible
definitions of a feature's contribution when predictors are dependent \citep{chen2020}, we grade against
both: an interventional key that is ``true to the model'' and a conditional key that is ``true to the data''.

We compare seven post hoc explainers---interventional SHAP (exact for additive models, TreeSHAP for gradient
boosting), conditional SHAP, KernelSHAP, LIME, permutation importance, Shapley--Lorenz values and Rank Graduation
Explainability---on three criteria measured with the rank graduation metrics of the SAFE AI framework
\citep{giudici2025rga,babaei2025,giudici2026safe}, applied here to explanations rather than to predictions:
\emph{fidelity}, the agreement between the estimated and the true explanation as the training sample shrinks (AURGA);
\emph{explainability}, how much the explanation changes when its own most important variables are
removed, which in practice measures how strongly it concentrates importance on a few variables, and which we
therefore call \emph{concentration} (AURGE); and \emph{robustness}, how little the explanation changes when the inputs are perturbed
(AURGR). In each, the true or the unperturbed explanation plays the role of the response and the estimated or perturbed
explanation that of the prediction, so that the three criteria share one rank-based scale from 0 to 1. Our central message is
that an explanation method cannot be judged on any one of these criteria: the method that is best on one of them is
often not the best on the others. We instead combine them, and because there is no single right
weighting, we compare the weightings as a portfolio manager compares portfolios: for each weighting, the mean combined
score of a method over models and portfolios is its return and its standard deviation its risk, and the efficient
frontier \citep{markowitz1952} shows which methods are worth choosing for some weighting and which are dominated for
all. The known truth also lets us address five further questions. Do explanations recover the true drivers, their ranking and direction, and each
borrower's attributions (RQ1)? Which features of the data break them: correlation, nonlinearity,
interactions, sample size or a low default rate (RQ2)? When they fail, is the error in the fitted model or in
the explanation method (RQ3)? Can a validator who does not know the truth tell which model is best
explained, using accuracy measures (RQ4)? And do the reasons given to an individual declined
applicant---the top risk-increasing characteristics---match the true reasons (RQ5)? Finally, we show on a public
credit-card portfolio how a validator can apply the lessons when the truth is not known.

\section{Related work}
\paragraph{Evaluating explanations.} Many post hoc explanation methods are available, but the problem of how to compare them is still
unsettled. A systematic review of more than 300 papers that introduce explanation methods finds that one in three
evaluates them only with anecdotal evidence, and proposes twelve properties of a good explanation, among them
correctness, compactness and continuity \citep{nauta2023}. \citet{herrera2025} reviews the criticisms of explainable AI and argues that its maturity should be assessed by practicality, auditability and governance, so that explanations support, rather than replace, human judgement. Where a ground truth can be built, it gives the most
direct test: the CLEVR-XAI benchmark, which renders synthetic images whose relevant objects are known, measures the share of
relevance placed on them, and finds large differences among ten explanation methods for neural networks
\citep{arras2022}. Without a ground truth, explanations can still be compared on how concentrated they are and on how
much they change when the training data change. \citet{calzarossa2025} measure concentration by the Lorenz Zonoid of
the importance shares and robustness by bootstrap resampling, counting a feature as significant when the 5th
percentile of its importance exceeds the share of a uniform allocation. In credit scoring, \citet{ballegeer2025} show
that SHAP and LIME explanations of cost-sensitive classifiers are less stable across resamples than those of
conventional models, and increasingly so as defaults become rarer. Robustness and concentration, however, say
nothing about whether an explanation is right: a robust explanation is not necessarily a faithful one. Several
criteria are therefore needed, and combining them into one judgement is a fusion problem of its own: \citet{nauta2023}
recommend evaluating several properties together, and the SAFE AI framework fuses accuracy, explainability and
robustness into one score for the model \citep{giudici2026safe}, measuring each as the area under a rank graduation
curve that degrades as the data, the variables or the inputs are perturbed, and combining the three areas by
arithmetic, geometric or quadratic means. We use these areas for explanations rather than for predictions, and we
compare their weightings by an efficient frontier instead of fixing one. We thus contribute to the evaluation of post hoc
explanations a methodology that combines fidelity to a known truth (when available), the concentration of explanations
and their robustness into a combined score, and compares the weightings of the three criteria by an efficient frontier.

\paragraph{Shapley values.} Shapley values attribute a prediction to its inputs through the value function $v(S)$ of a coalitional game
\citep{strumbelj2014,lundberg2017}. While exact computational algorithms exist for tree ensembles \citep{lundberg2020}, for
any other model they are estimated, for example by KernelSHAP, a weighted regression on sampled coalitions
\citep{lundberg2017}. LIME instead fits a sparse linear surrogate to the model's predictions around each instance
\citep{ribeiro2016}; it is not a Shapley method, but with SHAP it is the most used local explainer in credit scoring
\citep{ballegeer2025}. When predictors are dependent, the choice of $v(S)$ matters. The interventional
choice breaks the dependence and evaluates the model off the data manifold; the conditional choice respects
the dependence and can assign credit to features that the model does not use \citep{chen2020}.
\citet{janzing2020} argue for the interventional choice on causal grounds, \citet{heskes2020} propose causal
Shapley values, \citet{sundararajan2020} show that different value functions yield different ``Shapley values'', and
\citet{covert2021} unify removal-based explanations; \citet{kumar2020} discuss problems with both choices as
measures of feature importance. Permutation-based importance can extrapolate far outside the data when features
are dependent \citep{hooker2021}, and explanations can be manipulated to hide a model's true behaviour
\citep{slack2020}. Synthetic benchmarks with a known ground truth have been proposed for evaluating explanation
methods in general \citep{liu2021synthetic,agarwal2022openxai}; our study builds such a benchmark for credit
scoring, with exact interventional and Monte Carlo conditional Shapley keys, the model classes used by banks and the
validation measures used in practice. Estimating
conditional values requires a model of the feature distribution, and \citet{aas2021} propose Gaussian and
related approximations. In credit risk, \citet{bracke2019} apply Shapley-based explanations to a default model at the Bank of England,
\citet{bucker2022} discuss transparency, auditability and explainability of machine-learning credit scoring, and
\citet{bussmann2021} combine Shapley values with correlation
networks to explain a gradient-boosting scoring model. The SAFE AI framework of Giudici and coauthors
measures accuracy, explainability and robustness on a common rank-based scale: Shapley--Lorenz values
decompose the Lorenz Zonoid of the predictions \citep{giudici2021slx}, Rank Graduation Accuracy (RGA)
generalises the AUC \citep{giudici2025rga}, and the Rank Graduation Box adds explainability and robustness
counterparts \citep{babaei2025}, which \citet{giudici2026safe} integrate into one score. All these measures are
computed without knowledge of the true process; our contribution is an integrated framework that also asks whether the explanations agree with it, and that weighs such agreement against their concentration and robustness by an efficient frontier.

\section{Simulation design}
\subsection{Features and dependence}
We assume that each borrower has twelve characteristics, shown in Table~\ref{tab:features}: eight drivers of default (income,
debt-to-income ratio, revolving utilisation, past delinquencies, credit age, loan-to-value ratio, credit
inquiries and employment tenure) and four null features, with no effect on default. Three of the null features
are proxies, each strongly correlated with one driver (savings ratio with income, number of accounts with
credit age, card balance with utilisation); the fourth is independent noise. Dependence is generated by a
Gaussian copula: a latent vector $Z\sim N(0,\Sigma(\rho))$ with $\Sigma(\rho)=I+\rho A$, where $A$ fixes the
sign and relative strength of each link (0.9 for proxy links, $\pm$0.3--0.5 for economic links), is mapped to
realistic marginal distributions $X_j=F_j^{-1}(\Phi(Z_j))$: lognormal income and balances, beta ratios, Poisson counts and
gamma durations. The scalar $\rho\in\{0,0.4,0.8\}$ sets the overall strength of dependence.

\begin{table}[h]\centering\small
\caption{Simulated borrower characteristics. Null features have no effect on default; the proxies are
correlated with the driver in parentheses.}\label{tab:features}
\begin{tabular}{lll}\toprule
Feature & Role & Marginal distribution\\\midrule
Income (kEUR) & driver, protective & lognormal\\
Debt-to-income & driver & Beta(3, 6)\\
Revolving utilisation & driver & Beta(1.2, 2)\\
Past delinquencies & driver & Poisson(0.4)\\
Credit age (years) & driver, protective & Gamma(3, 3)\\
Loan-to-value & driver & Beta(6, 3)\\
Credit inquiries & weak driver & Poisson(1.2)\\
Employment tenure (years) & weak driver, protective & Gamma(2, 2.5)\\
Savings ratio & null (proxy of income) & Beta(2, 8)\\
Number of accounts & null (proxy of credit age) & Poisson(6)\\
Card balance (kEUR) & null (proxy of utilisation) & lognormal\\
Noise & null, independent & standard normal\\\bottomrule
\end{tabular}
\end{table}

\subsection{True default process}
\begin{figure}[!htbp]\centering
\makebox[\textwidth][c]{\includegraphics[width=7.2in]{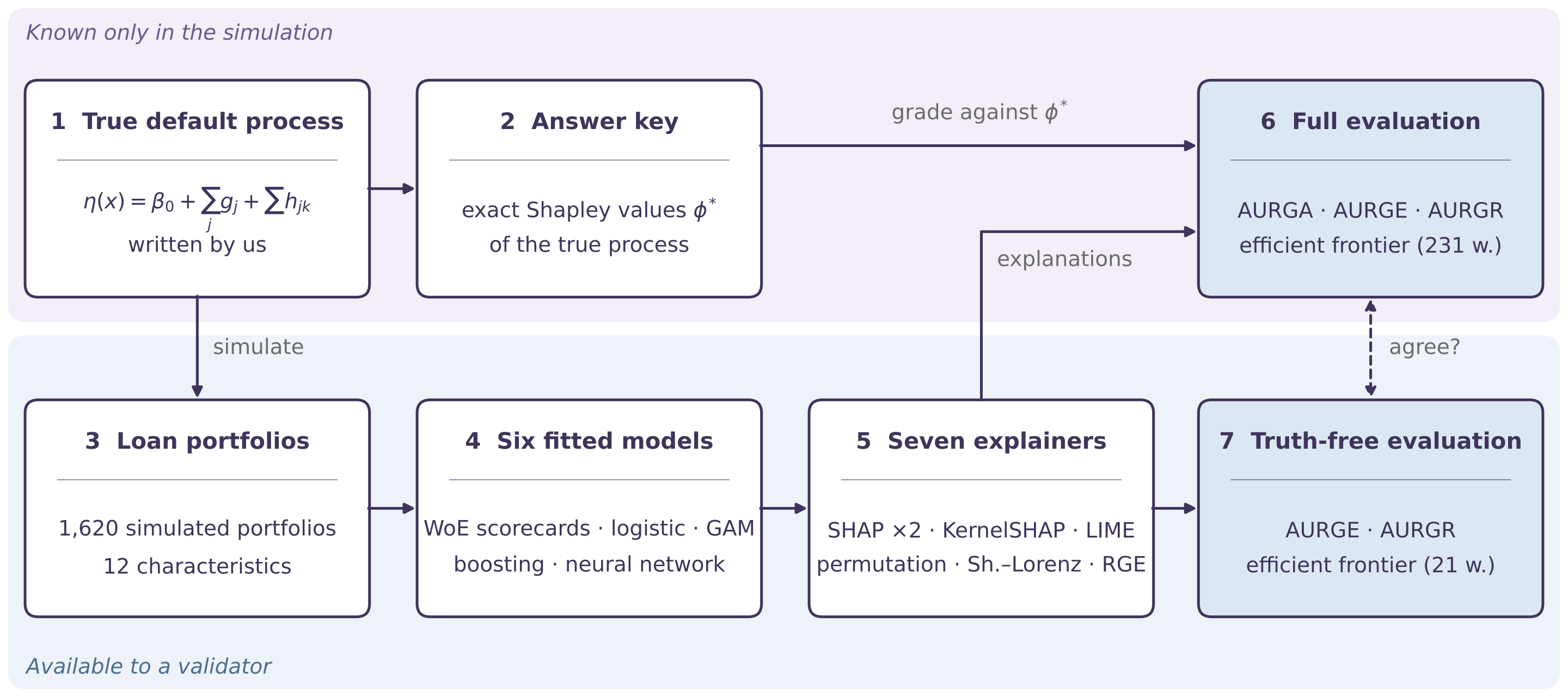}}
\caption{Study design. A default process generates each loan portfolio; six models are
fitted and explained, and every explanation is graded against the Shapley values of the true process (exact for the
interventional key, a Monte Carlo estimate for the conditional key), on fidelity, concentration and robustness, combined
by an efficient frontier. A truth-free branch uses only concentration and robustness, as a validator of a real model
must; within a full evaluation it can be compared with the known-truth branch on the same metrics.}
\label{fig:pipeline}
\end{figure}

We assume that default is generated as
\begin{equation}
Y\sim\mathrm{Bernoulli}\{\sigma(\eta(X))\},
\qquad 
\eta(x)=\beta_0+\sum_{j}g_j(x_j)+\sum_{(j,k)}h_{jk}(x_j,x_k),
\end{equation}
in three different scenarios. In the \emph{linear} scenario every $g_j$ is linear except that of income, which enters through its
logarithm in all three scenarios, and there are no interactions; a logistic regression on raw income is therefore
slightly misspecified. In the
\emph{nonlinear} scenario the debt-to-income effect is convex above 0.40, utilisation acts through a smooth
threshold at 0.70, delinquencies act concavely and credit age saturates. The \emph{interaction} scenario adds
two pairwise terms, debt-to-income $\times$ loan-to-value and utilisation $\times$ delinquencies. The intercept
$\beta_0$ is calibrated by bisection so that the portfolio default rate equals 2\% or 8\%. Training portfolios
have $n\in\{5{,}000;\,20{,}000;\,100{,}000\}$ borrowers, and each fitted model is evaluated on a fresh test
portfolio of 20,000 borrowers. Crossing three scenarios, three correlation levels, three sample sizes and two
default rates gives 54 settings; each is replicated 30 times with independent seeds, so the study comprises
1,620 simulated portfolios. Interventional attributions are compared on 1,000 test borrowers per portfolio and
conditional attributions on 200. Figure~\ref{fig:pipeline} summarises the simulation design and 
the
evaluation process.

\begin{figure}[!htbp]\centering
\makebox[\textwidth][c]{\includegraphics[width=7.2in]{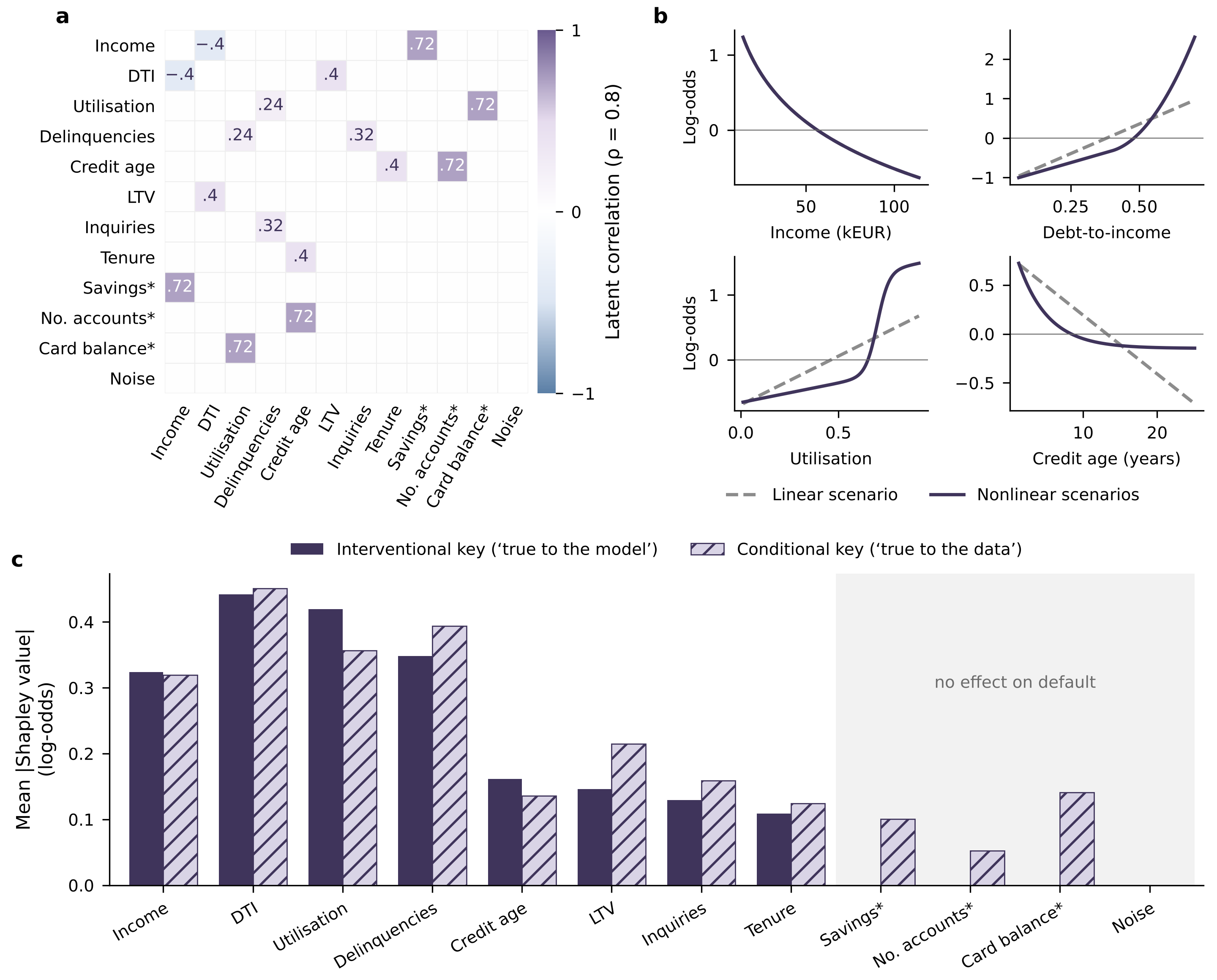}}
\caption{The answer key. (a) Latent correlations at $\rho=0.8$ (diagonal omitted); an asterisk marks the three
look-alike proxies, which have no effect on default; the noise feature is independent. (b) True effect shapes on the
log-odds scale in the linear scenario (dashed) and the nonlinear and interaction scenarios (solid); the income effect is
the same in all scenarios. (c) True importance (mean absolute Shapley value) of each feature under the interventional
(``true to the model'') and conditional (``true to the data'') keys, averaged over the 180 interaction-scenario portfolios
at $\rho=0.8$. Under the conditional key the proxies earn 12\% of total importance.}
\label{fig:dgp}
\end{figure}

\subsection{Exact ground-truth explanations}
\begin{figure}[!htbp]\centering
\makebox[\textwidth][c]{\includegraphics[width=7.2in]{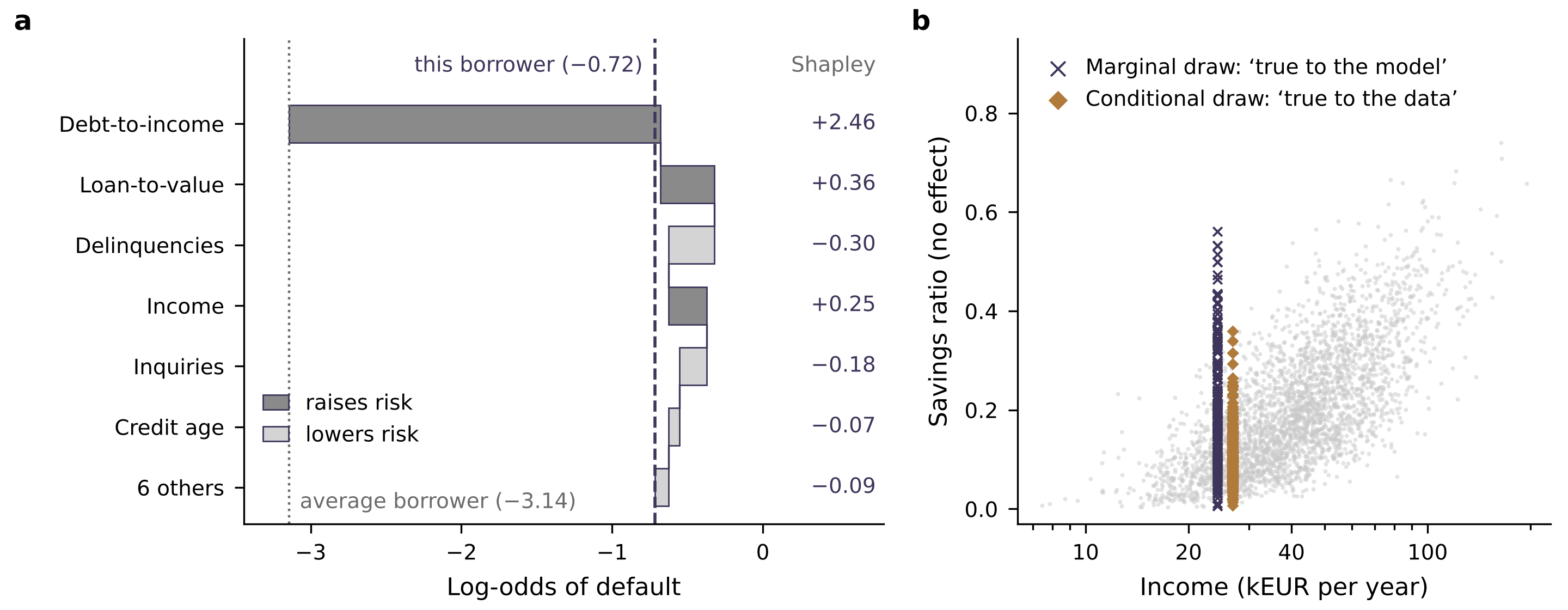}}
\caption{What a Shapley explanation is. (a) Exact interventional Shapley values of the true model for one
simulated borrower (interaction scenario, $\rho=0.8$, true probability of default 33\%). Each bar moves the score
from the average borrower's log-odds to this borrower's (dark grey raises risk, light grey lowers it); the six largest contributions are shown and the other
six are summed. (b) The two answer keys differ in how they fill in a feature that is left out. For a borrower with
a given income, the interventional key draws the savings ratio from its whole distribution (crosses), ignoring
that savings move with income; the conditional key draws it from its distribution given that income (diamonds).
Background: 3,000 simulated borrowers at $\rho=0.8$; the two
strips are offset sideways for visibility and share the same income.}
\label{fig:shapley}
\end{figure}

Because Shapley values are linear in the game and $\eta$ contains terms in at most two features, the
interventional Shapley values of the true model, $v(S)=\mathrm{E}_{X_{\bar S}}[\eta(x_S,X_{\bar S})]$, have
a closed form. A main effect contributes $\phi_j=g_j(x_j)-\mathrm{E}\,g_j(X_j)$ to its own feature only, and a
pairwise term contributes
\begin{equation}
\phi_j=\tfrac12\big[\mathrm{E}_{X_k}h(x_j,X_k)-\mathrm{E}\,h(X_j,X_k)\big]
      +\tfrac12\big[h(x_j,x_k)-\mathrm{E}_{X_j}h(X_j,x_k)\big]
\end{equation}
to feature $j$, and symmetrically to $k$. The values are therefore exact up to the Monte Carlo error of the
expectations over a background sample, sum to $\eta(x)-\mathrm{E}\,\eta(X)$ and are exactly zero for every
null feature. The conditional values, $v(S)=\mathrm{E}[\eta(X)\mid Z_S=z_S]$, use the exact Gaussian
conditional law of the latent copula and are estimated by antithetic permutation sampling with common random
numbers (32 permutations, 128 inner draws). This key is therefore a Monte Carlo estimate rather than exact, and for
the three count features it conditions on the latent copula value, which is slightly finer than conditioning on
the observed count. Both keys pass unit tests of additivity, of zero attribution to null features (interventional key)
and of efficiency (conditional key). Figures~\ref{fig:dgp} and~\ref{fig:shapley} illustrate both keys.

\section{Models and explanations}
\begin{figure}[!htbp]\centering
\makebox[\textwidth][c]{\includegraphics[width=7.2in]{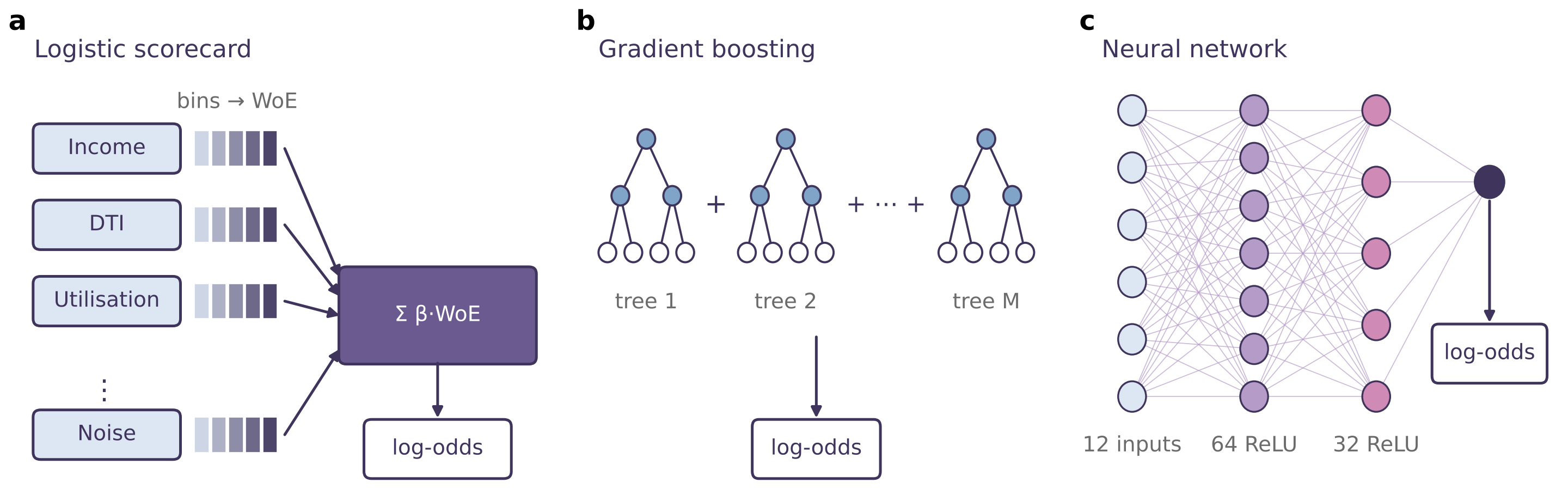}}
\caption{The three main model classes. (a) The logistic scorecard bins each characteristic (ten bins in our models; five drawn), replaces each bin by its
weight of evidence and adds the weighted values, so its log-odds is a sum of one step function per
characteristic. (b) Gradient boosting adds many shallow trees (depth four in our models), each fitted to the
errors of those before it; splits on several characteristics let it capture curves and interactions. (c) The
neural network passes the twelve standardised characteristics through two hidden layers of ReLU units
(drawn reduced) to one output. The screened scorecard, the logistic regression and the GAM are additive like the
scorecard, with no binning (logistic regression) or smooth curves (GAM) in place of step functions.}
\label{fig:models}
\end{figure}

\paragraph{Models.} We fit six models. (i) The \emph{scorecard} bins each characteristic at ten quantiles,
replaces each bin by its weight of evidence (WoE; \citealp{siddiqi2006}) and fits an $L_2$-penalised logistic
regression (inverse penalty $C=1$, no class weights) on all twelve characteristics. (ii) The \emph{screened
scorecard} is the same model after the information-value (IV) screening that practitioners apply: characteristics
with IV below 0.02, computed on five coarse classes, are dropped. (iii) \emph{Logistic regression} is fitted on the
standardised raw characteristics, without binning. (iv) The \emph{generalised additive model} (GAM) maps each
characteristic to its empirical quantile, expands it in a cubic B-spline basis with six knots and fits an
$L_2$-penalised logistic regression, so that its log-odds is a sum of one smooth curve per characteristic.
(v) \emph{Gradient boosting} uses XGBoost \citep{chen2016} with histogram trees of depth four, learning rate 0.03 and
early stopping on a 20\% validation split. (vi) The \emph{neural network} is a multilayer perceptron with two
hidden layers of ReLU units on standardised inputs, trained with Adam. Its size and penalty are chosen from six
settings (64--32 or 32--16 units; $L_2$ penalty $10^{-4}$, $10^{-3}$ or $10^{-2}$), by validation log loss on a 20\%
split, and training stops when the validation log loss has not improved for 20 epochs, keeping the best weights.
Monitoring log loss rather than accuracy matters with rare defaults, where a constant prediction is already
accurate. An oracle equal to the true log-odds is explained by the same methods: this isolates the error of the
explanation method from the error of the fitted model. Figure~\ref{fig:models} sketches the three main model
classes.

\paragraph{Explanations.} All attributions are computed on the log-odds scale. Interventional Shapley values
use an independent background of 200 training borrowers: they are exact for the four additive models,
exact TreeSHAP for gradient boosting, and permutation estimates for the neural network. Conditional
values follow the Gaussian approach of \citet{aas2021}: the validator, who does not know the copula, fits a
multivariate normal to the standardised predictors and samples the absent features from its conditional law.
Global importance is also measured by permutation importance (the rise in log loss when a column is
shuffled; \citealp{fisher2019}), by Shapley--Lorenz values \citep{giudici2021slx}, with coalitions evaluated by marginalising absent features over
a background sample rather than by refitting a model for each coalition as in the original proposal (a variant: 30
background borrowers, 10 random feature orderings, 1,000 test borrowers), and by Rank Graduation Explainability,
$\mathrm{RGE}_k = 1-\mathrm{RGA}(\hat y,\hat y_{-k})$, where $\hat y_{-k}$ are the predictions of the model
refitted without feature $k$ on a subsample of at most 20,000 borrowers \citep{babaei2025}. Two model-agnostic
baselines complete the comparison. KernelSHAP \citep{lundberg2017} estimates interventional Shapley values by a
weighted regression on 500 sampled coalitions per borrower, with the background summarised by 50 $k$-means
centroids, as is usual in practice; in a pilot, 500 coalitions changed the attributions by at most 3.4\% relative to
the library default of about 2,000, with the same global ranking. LIME \citep{ribeiro2016} fits, for each borrower,
a weighted linear model on 1,000 perturbed samples of the quartile-discretised characteristics (library defaults),
and its coefficients serve as attributions. Both explain 100 borrowers per fitted model on the log-odds scale; their
importances are compared with the true interventional importances of the same 100 borrowers.

\section{Evaluation metrics}
\subsection{Accuracy and fidelity to the truth}
Model accuracy is measured on the test portfolio by the AUC and the Brier score. For RQ4 we record, in each simulated
portfolio, whether the model that is best by a truth-free accuracy measure is also the model whose explanations are
closest to the truth. Global importance is measured by $I_j=n^{-1}\sum_i|\phi_{ij}|$. We report the Spearman and Kendall rank correlations
between estimated and true importance, the recall of the five truly most important features among the five
estimated, the \emph{null mass}---the share of total importance placed on features with no effect---and sign
agreement, the share of drivers whose estimated direction (the sign of the correlation between $x_j$ and
$\phi_j$) matches the truth. Locally, we report the median relative error $\|\phi_i-\phi_i^*\|/\|\phi_i^*\|$,
the median per-borrower correlation between $\phi_i$ and $\phi_i^*$, and reason-code agreement, the Jaccard
overlap between the three largest risk-increasing contributions of the estimate and of the truth. Because
reasons are given in practice only to declined applicants, we also compute, among the 20\% of explained borrowers
with the highest predicted probability of default, the top-three and top-four overlaps and the share whose largest
risk-increasing contribution is the true largest one (``first reason correct'').

\subsection{Rank graduation metrics of explanations}\label{sec:rg}
The comparison of the seven explanation methods uses the rank graduation family
\citep{giudici2025rga,babaei2025,giudici2026safe}, applied to explanations. For two vectors $y$ and $\hat y$ of length
$m$, let $y_{[1]}\le\dots\le y_{[m]}$ be the values of $y$ in increasing order and $y_{\langle i\rangle}$ the value of
$y$ at the element with the $i$-th smallest $\hat y$ (averaged over ties in $\hat y$). The Rank Graduation Accuracy
\begin{equation}
\mathrm{RGA}(y,\hat y)=\frac{\sum_{i=1}^m i\,y_{\langle i\rangle}-\sum_{i=1}^m i\,y_{[m+1-i]}}
{\sum_{i=1}^m i\,y_{[i]}-\sum_{i=1}^m i\,y_{[m+1-i]}}
\end{equation}
is 1 when $\hat y$ orders $y$ as $y$ orders itself, 0 when it orders it in reverse, and about 0.5 for an unrelated
ordering; unlike a rank correlation, it weights each element by its value of $y$, so swapping two large values costs
more than swapping two small ones. Each criterion is the area under a curve of RGA values as a test is made gradually
harder, normalised to $[0,1]$ by the length of its horizontal axis.

\emph{Fidelity (AURGA).} The true global importance $I^*$ of the twelve features plays the role of $y$ and the
estimated importance $\hat I$ that of $\hat y$. The test is made harder by removing training data: for each setting
of the design, independent portfolios of $n=100{,}000$, 50,000, 20,000, 10,000 and 5,000 borrowers are drawn, the models
are fitted and explained on each, and RGA is plotted against the share of data removed, $1-n/100{,}000$ (0 to 0.95);
the curve therefore reflects sampling variation as well as the loss of data. Each method is graded against the truth it
targets (conditional SHAP against the conditional key, the others against the interventional key; KernelSHAP and LIME
against the interventional importance of the same 100 borrowers they explain).

\emph{Explainability, measured as concentration (AURGE).} At $n=20{,}000$, the variables are removed one at a time in the order of the method's
own estimated importance, as a user of the explanation would, and the method explains the model again: the full
explanation $\hat I$ plays the role of $y$ and the explanation without the first $k$ variables, $\hat I_{-(k)}$, that
of $\hat y$. A variable is removed by holding it at its training mean inside the model, in the borrowers being
explained and in the background, so that the model no longer depends on it; its importance is then zero (exactly so
for KernelSHAP, permutation importance and Shapley--Lorenz values; the other methods still give it a small share in
some cases, which is set to zero). Following \citet{babaei2025},
$\mathrm{RGE}_k=1-\mathrm{RGA}(\hat I,\hat I_{-(k)})$; since an unrelated ordering gives RGA of about 0.5, we use
$\min\{1,2\,\mathrm{RGE}_k\}$, which runs from 0 to 1, and AURGE is its area over $k/K$, $k=0,\dots,12$. Because RGA
weights each variable by its value of $y$, removing the variables that carry most of an explanation's importance
changes it most, so AURGE is higher for explanations that concentrate their importance on few variables. In
our runs this effect dominates: setting the top-$k$ shares of the unperturbed explanation to zero, without explaining
the model again, reproduces the curve almost exactly (correlation 0.999 for $k=1$), so AURGE is in practice a measure
of concentration, and we call this criterion \emph{concentration} from here on. To interpret it, we also report the
Gini concentration of an explanation, the Gini coefficient of its importance shares, $C(I)=2\,\mathrm{Cov}(I,\mathrm{rank}(I))/(K\bar I)$ for $K=12$ features \citep{calzarossa2025}: 0
when all features are equally important and $(K-1)/K$ when one feature carries everything. In our design the true
explanation has a known Gini concentration, so we can ask whether a method is more or less concentrated than the truth.

\emph{Robustness (AURGR).} At $n=20{,}000$, Gaussian noise with standard deviation $\alpha\sigma_j$, where $\sigma_j$ is
the training standard deviation of feature $j$, is added to the nine continuous features of the borrowers being
explained ($\alpha=1,2,\dots,5$); the three counts (past delinquencies, inquiries and number of accounts) are left
unchanged, because noise on a count that a scorecard bins at integer edges acts as a step rather than a gradual
perturbation. The model, the training data and the background are unchanged, and the explainers use the same random
seeds. The importance $\hat I_\alpha$ is computed again, $\mathrm{RGR}(\alpha)=\mathrm{RGA}(\hat I,\hat I_\alpha)$, with
$\mathrm{RGR}(0)=1$, and AURGR is its area over $\alpha\in[0,5]$, divided by 5. Noise of up to five standard
deviations is strong on purpose: with noise of at most one standard deviation every method keeps AURGR between 0.994
and 0.999, so robustness cannot tell the methods apart; we increased the noise until it did, and we report how the
results depend on the noise level.

The three scores are computed on 90 portfolios of the design (all scenarios, correlations and default rates, five
replications), for the six fitted models and the seven explainers, that is, 540 model--portfolio cases per explainer.

\subsection{Combining metrics: the efficient frontier}\label{sec:frontier}
For a weighting $w=(w_A,w_E,w_R)$, $w\ge0$, $w_A+w_E+w_R=1$, the combined score of an explainer in a case is
$S_w=w_A\,\mathrm{AURGA}+w_E\,\mathrm{AURGE}+w_R\,\mathrm{AURGR}$. As in portfolio selection \citep{markowitz1952}, where
assets are combined with weights and a portfolio is judged by its mean return and its risk, we judge an explainer at a
given weighting by the mean $\mu(w)$ of $S_w$ over the 540 cases (its return) and by its standard deviation $\sigma(w)$
across them (its risk): an explainer whose score depends little on the model and the data is the safer choice in
advance. An explainer is efficient at $w$ if no other explainer has both a higher or equal mean and a lower or equal
standard deviation, one of them strictly. We evaluate every weighting on a grid of step 0.05 (231 weightings) and report,
for each explainer, the share of weightings at which it is efficient and at which it has the highest mean; for each
explainer we also draw its own frontier, the weightings that no other weighting of the same explainer improves on in
both mean and risk. Since fidelity needs the truth, a validator of a real model can use only concentration and
robustness; we therefore repeat the analysis with $S_w=w_E\,\mathrm{AURGE}+w_R\,\mathrm{AURGR}$ (21 weightings), on the
simulated portfolios and on real data.

\section{Results: simulated data}
All numbers are means over portfolios; 95\% confidence intervals are shown in the figures and given in the
summary tables, and are quoted in the text only for the accuracy comparison. The summary tables behind every numerical result
are in the code repository (see Data and code availability); the tables that support the efficient frontier are in the
Appendix. As a consistency check, the scorecard and gradient-boosting results are
identical, to every digit, in two runs of the full design with the same seeds, which confirms that the
pipeline is reproducible.

\subsection{Accuracy}
\begin{figure}[!htbp]\centering
\makebox[\textwidth][c]{\includegraphics[width=7.2in]{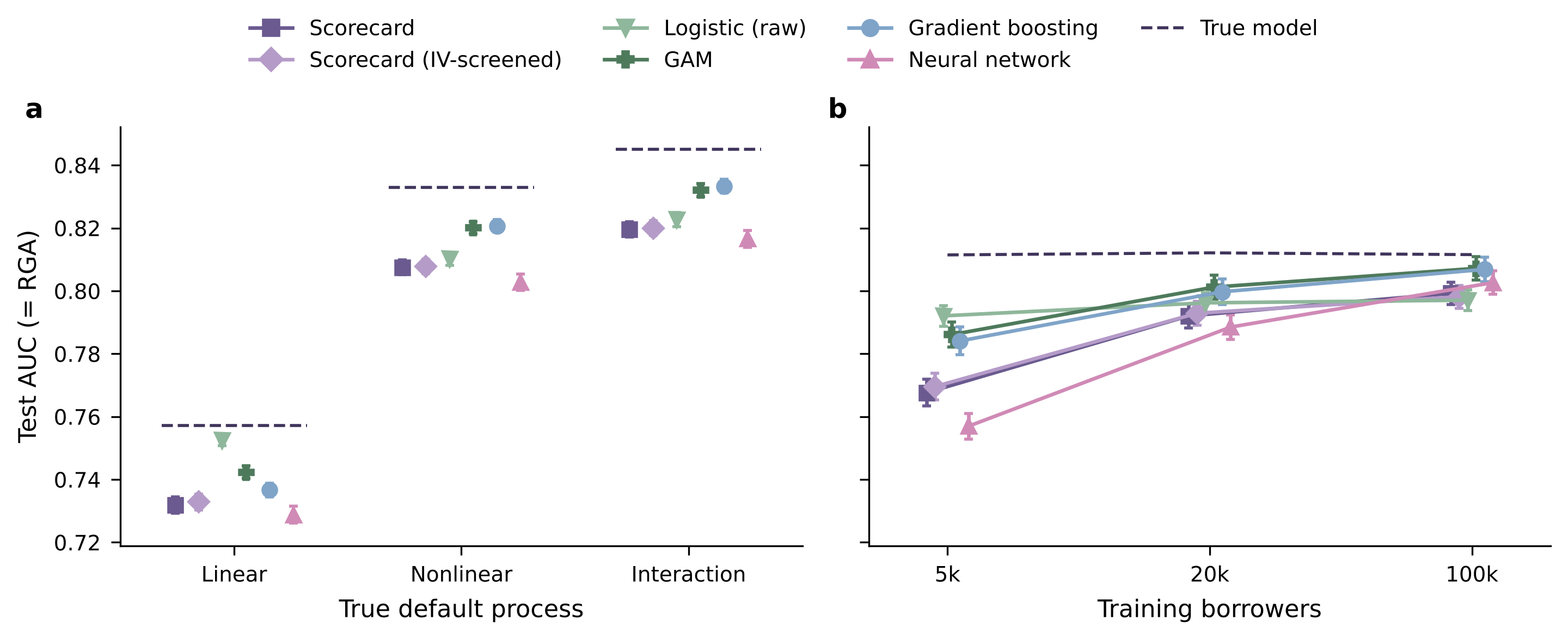}}
\caption{Accuracy. (a) Test AUC by scenario; dashed ticks mark the true model. (b) Test AUC by training-sample
size; dashed line: true model. Means over 540 portfolios per point; bars are 95\% confidence intervals (smaller than
the marker where not visible). RGA equals AUC throughout.}
\label{fig:acc}
\end{figure}

Figure~\ref{fig:acc} shows that three models are almost equally accurate on average: the GAM (pooled test AUC
$0.798\pm0.002$), gradient boosting ($0.797\pm0.002$) and logistic regression ($0.795\pm0.002$); a little behind come
the screened and unscreened scorecards ($0.787$ and $0.786$) and the neural network ($0.783\pm0.002$); the true model
reaches $0.812$. Which model is most accurate depends on the truth. In line with expectations, when the true log-odds is linear, logistic
regression comes closest to the true model (0.752 against 0.757); with nonlinear effects and interactions,
gradient boosting and the GAM lead (0.833 and 0.832 in the interaction scenario, against 0.845). Logistic
regression is also the most accurate with only 5,000 borrowers (0.792), while gradient boosting and the GAM lead
at 100,000 (both 0.807). The neural network needs the most data: its AUC rises from 0.757 at 5,000 borrowers to
0.803 at 100,000, and it learns in every portfolio, including those with only 100 defaults (mean AUC 0.750). RGA
equals the AUC in all 11,340 model--portfolio evaluations (largest difference $2\times10^{-16}$), as its
construction implies for a binary outcome \citep{giudici2025rga}; we therefore report the AUC.

\subsection{Recovery of the true drivers}
\begin{figure}[!htbp]\centering
\makebox[\textwidth][c]{\includegraphics[width=7.2in]{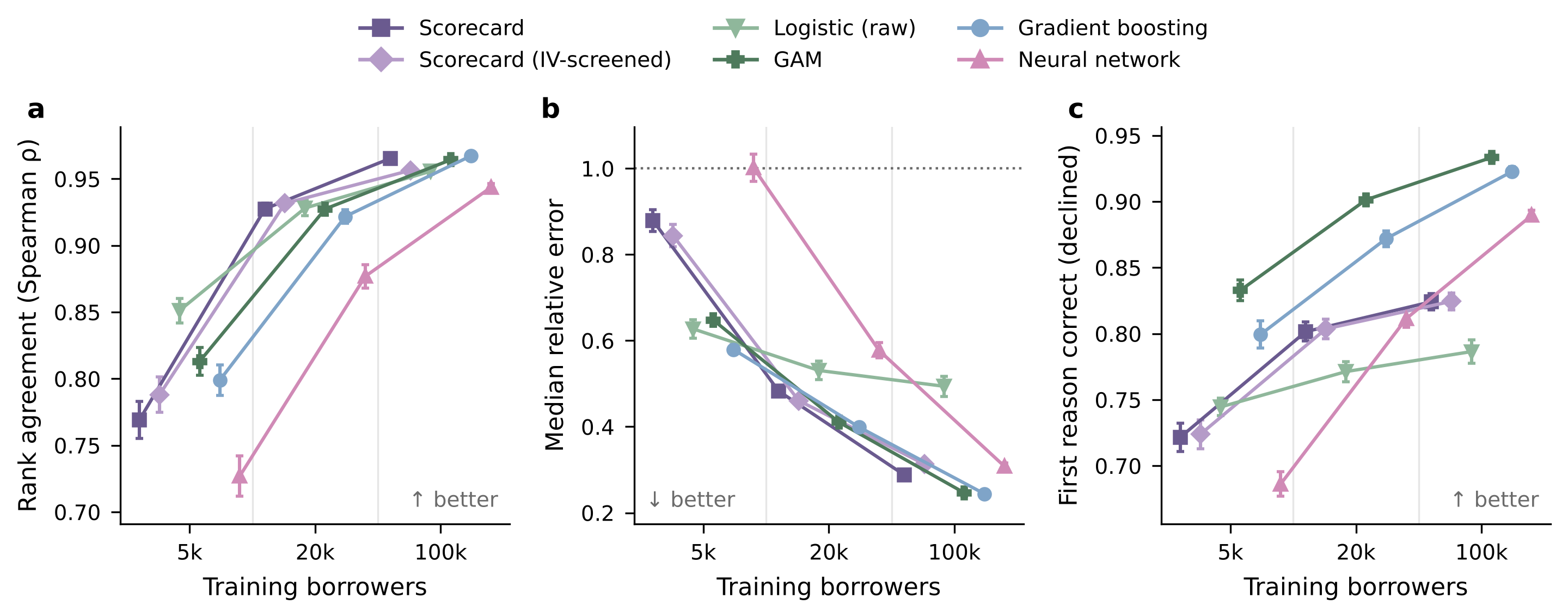}}
\caption{Recovery of the true drivers by interventional SHAP. (a) Spearman correlation between estimated and
true global importance. (b) Median relative error of each borrower's attribution vector; the dotted line at 1 is the
error of reporting zero for every feature. (c) Among declined applicants (the 20\% with the highest predicted PD),
the share whose largest risk-increasing reason is the true largest one. Means over 540 portfolios per point (all
scenarios, correlations and default rates); 95\% confidence intervals.}
\label{fig:rec}
\end{figure}

Figure~\ref{fig:rec}a shows that with 100,000 borrowers every model recovers the true ranking of drivers. Over all twelve
features, the Spearman correlation with the true importance is 0.967 for gradient boosting, 0.965 for the scorecard, 0.964 for the GAM,
0.957 for the screened scorecard, 0.956 for logistic regression, and 0.944 for the neural network. With 5,000 borrowers
it falls to 0.73--0.85, with logistic regression best (0.851) and the neural network worst (0.727). Because the four
no-effect features tie at zero in the truth, this partly rewards placing drivers above them; over the eight drivers
alone the agreement is 0.91--0.95 at 100,000 borrowers and 0.73--0.82 at 5,000. The direction
of the drivers' effects is almost always right (98.3--99.7\% of drivers), except for the screened scorecard
(92.0\%), whose screening drops weak true drivers---employment tenure in 38\%, recent inquiries in 16\%,
loan-to-value in 5\% and credit age in 4\% of portfolios---while keeping the pure-noise feature in 17\% and look-alikes in 31--65\%. On average the estimated top
five contains 4.3--4.5 of the five truly most important drivers for every model.

Figure~\ref{fig:rec}b shows that borrower-level attributions are harder. The median relative error falls from 0.58--1.00
at 5,000 borrowers to 0.24--0.49 at 100,000. Gradient boosting has the smallest error at small samples (0.58),
and gradient boosting and the GAM share the smallest at 100,000 (0.24 and 0.25). Logistic regression shows a
different pattern: its error is the lowest of all models in the linear scenario (0.22, and 0.13 at 100,000
borrowers), but when the truth is nonlinear it stays at 0.67--0.69 even with 100,000 borrowers, because a linear model cannot reproduce
curved effects and interactions borrower by borrower. A low default rate hurts as much as a small sample: moving
from 8\% to 2\% defaults raises the error of gradient boosting from 0.33 to 0.49 and of the neural network from 0.45
to 0.81. The model whose attributions are closest to the truth is therefore the one whose structure matches the
truth: logistic regression in 535 of the 540 linear-scenario portfolios, gradient boosting in 418 of the 540
interaction-scenario portfolios (the GAM in 108), and gradient boosting or the GAM in the nonlinear scenario (282
and 217). Over all 1,620 portfolios gradient boosting is best explained in 704, logistic regression in 553, the GAM
in 326 and the scorecards and the neural network together in 37.

\subsection{Reasons for decline}
Lenders must give reasons only to declined applicants. As naive benchmarks, a lender who gives every declined applicant the same reason
would name the true main reason in 38\% of cases if that reason is the one most often truly the main reason among
1,000 other borrowers of the same portfolio, and in 37\% if it is the most important characteristic overall (270 of
the main portfolios, five per setting, with declined applicants defined by their true risk).
Figure~\ref{fig:rec}c shows that, among the 20\% of borrowers with
the highest predicted risk, the GAM names the true main reason in 88.9\% of cases and gradient boosting in 86.5\%,
against 79.6\% for the neural network, 78.4\% and 78.2\% for the screened and unscreened scorecards and 76.7\% for
logistic regression. The gap persists at every sample size: with 5,000 borrowers the
GAM names the true main reason in 83.3\% of cases and the scorecard in 72.2\%; with 100,000 borrowers, in 93.3\% and
82.4\%. Compared within the same portfolio, the GAM names the true main reason 2.5 percentage points more often than
gradient boosting (95\% CI 2.2--2.7; ahead in 64\% of portfolios) and 10.7 points more often than the scorecard
(10.4--11.0; ahead in 98\%), while its AUC is only 0.001 higher than that of gradient boosting. The full top-three list overlaps with the true list by a Jaccard index of 0.73--0.80 among declined
applicants (top four: 0.71--0.77), higher than among all borrowers (0.49--0.63 at 5,000 borrowers), because the
reasons of high-risk borrowers are dominated by a few large contributions. Logistic regression, the best-explained
model in the linear scenario, gives the true main reason least often overall, because in the nonlinear scenarios
it attributes the risk of a borrower in the steep part of a curve to the wrong characteristic.

\subsection{Correlated proxies}
\begin{figure}[!htbp]\centering
\makebox[\textwidth][c]{\includegraphics[width=7.2in]{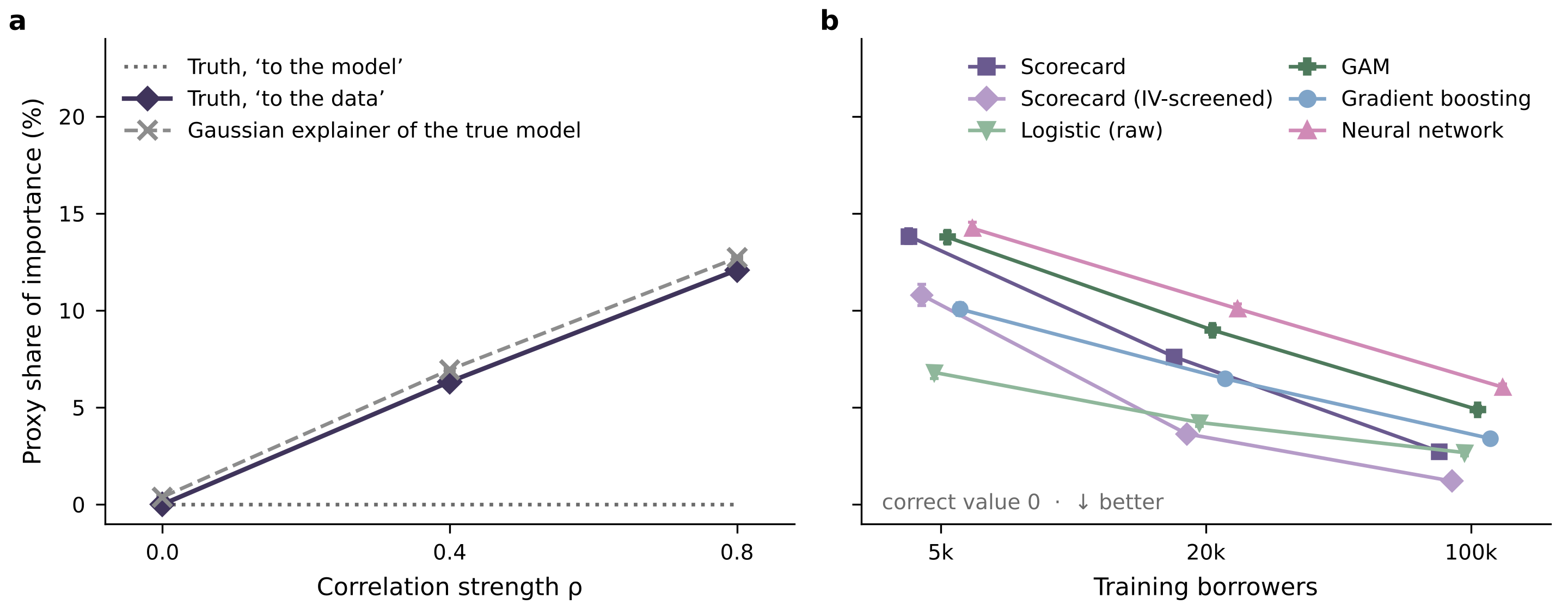}}
\caption{Look-alike features. (a) Share of importance that the three proxies deserve under the conditional key
(``to the data''), under the interventional key (``to the model'', always zero), and that the Gaussian
conditional explainer assigns when applied to the true model. (b) Share given to the proxies by interventional
SHAP of the fitted models, whose correct value is zero, pooled over the three correlation levels. 95\% confidence
intervals over portfolios.}
\label{fig:proxy}
\end{figure}

Under the interventional key the three look-alike features deserve exactly zero importance. The fitted models
nonetheless give them 7--14\% of total importance with 5,000 borrowers (logistic regression 6.8\%, gradient boosting
10.1\%, screened scorecard 10.8\%, GAM and scorecard 13.8\%, neural network 14.2\%) and 1.2--6.0\% with 100,000
(Figure~\ref{fig:proxy}b). For the flexible models this misplaced credit hardly depends on the correlation: pooled
over sample sizes it is 6.3, 6.4 and 7.2\% for gradient boosting at $\rho=0$, 0.4 and 0.8, and it falls for the
scorecard (8.8, 7.9 and 7.4\%). Proxy blame under interventional SHAP is therefore mostly estimation noise, which
shrinks with sample size; the pure-noise feature receives a comparable 0--5\%. Only logistic regression gives the
proxies clearly more at high correlation (3.5\% at $\rho=0$, 6.7\% at $\rho=0.8$), as a linear fit shares weight
between nearly collinear characteristics. At $\rho=0$ the look-alikes are uncorrelated with their drivers and act
as additional noise features.

Figure~\ref{fig:proxy}a shows that the conditional key tells a different story. Because a proxy carries information about
its driver, the conditional Shapley values of the true model give the three proxies 0, 6.3\% and 12.1\% of total
importance at $\rho=0$, 0.4 and 0.8. The practitioner's Gaussian conditional explainer, applied to the true model,
reproduces this closely (0.4, 6.9 and 12.7\%), and applied to the fitted models at $\rho=0.8$ it gives 11.4--13.9\%.
A validator who sees 12\% of importance on card balance cannot tell, from the number alone, whether it is a
legitimate ``true to the data'' share or a model error: the answer depends on which key the explanation is meant
to satisfy, and on the sample size.

\subsection{Model error versus explainer error}
\begin{figure}[!htbp]\centering
\includegraphics[width=3.5in]{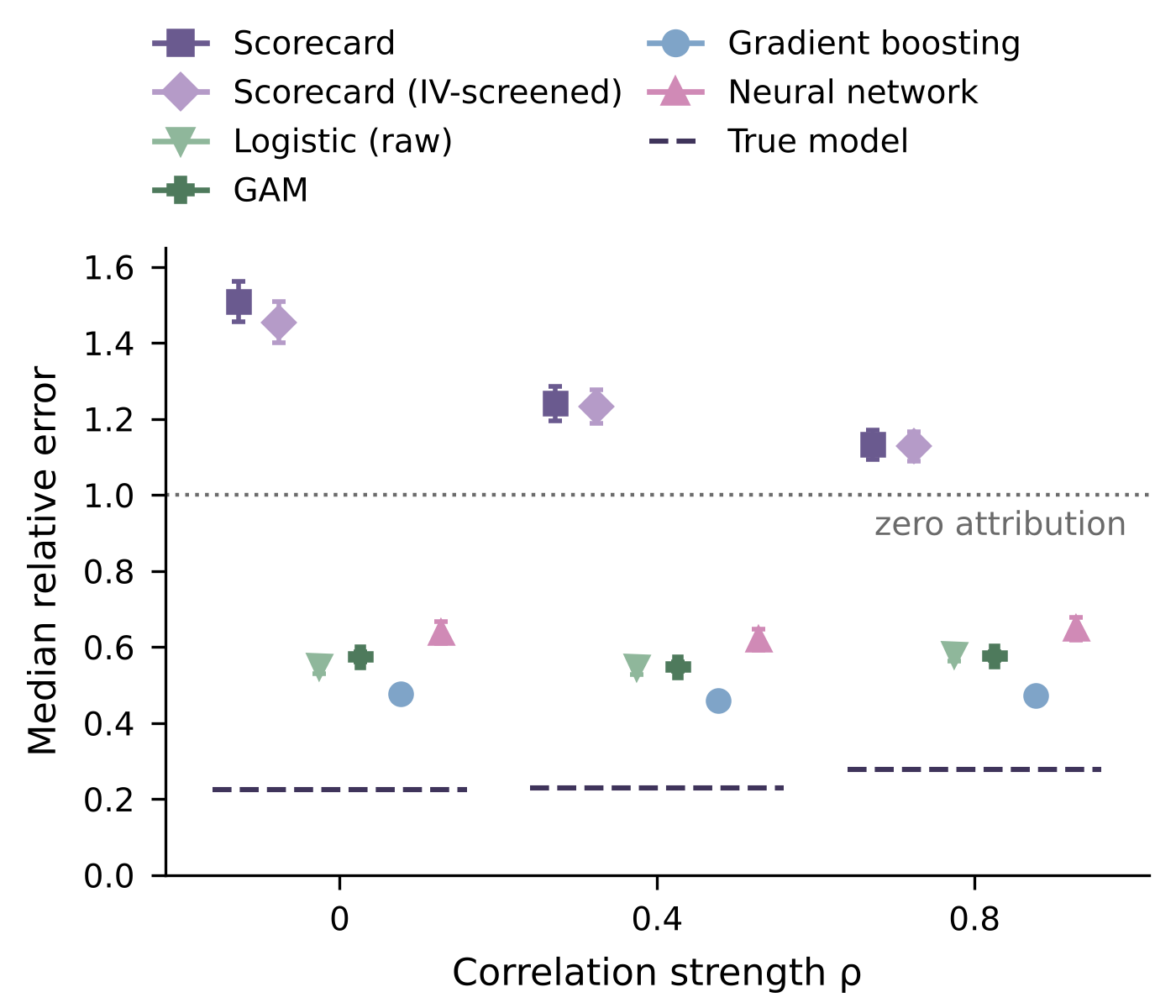}
\caption{Conditional explanations: error of the Gaussian conditional explainer against the conditional key,
applied to the true model (dashed ticks; explainer error and Monte Carlo noise only) and to each fitted model
(markers; explainer plus model error). The dotted line at 1 is the error of reporting zero for every feature.
Means of per-portfolio median relative errors over 540 portfolios per correlation level; 95\% confidence
intervals.}
\label{fig:err}
\end{figure}

For interventional SHAP the explainer is exact for the four additive models and for gradient boosting
(TreeSHAP), and the explainer and the truth use the same background sample, so every error reported above is model
error; only the neural network's permutation estimates (about 240 model evaluations per borrower) add sampling
error of their own. Figure~\ref{fig:err} shows that, for conditional explanations, the picture differs. Applied to the true
model, the Gaussian conditional explainer already has a median relative error of 0.22--0.28 against the conditional
key, rising with correlation, although it still ranks the drivers well (Spearman 0.95--0.98) and its top three
reasons overlap with the true three by a Jaccard index of 0.78--0.83. Part of this floor is Monte Carlo noise rather than the Gaussian approximation. In a
check on 15 interaction-scenario portfolios (20,000 borrowers, 8\% defaults), two independent estimates of the conditional key differ by a median
relative error of 0.12--0.13, and an estimator that uses the exact copula with the explainer's sampling budget has
an error of 0.16 against the key. The Gaussian explainer's error in the same portfolios is 0.24--0.30. Errors from
independent sources do not add linearly; if the sampling noise and the approximation error are roughly independent,
the Gaussian approximation of the copula and of the lognormal, Poisson and beta marginals accounts for an error of
about 0.18--0.25 ($\sqrt{0.24^2-0.16^2}$ to $\sqrt{0.30^2-0.16^2}$), more at higher correlation, so it is the larger
part of the floor. Fitted models add the rest: the total error
is 0.46--0.48 for gradient boosting, 0.55--0.58 for the GAM and logistic regression and 0.62--0.65 for the neural
network. For both scorecards it exceeds 1 (1.45--1.51 at $\rho=0$, 1.13 at $\rho=0.8$), worse than reporting zero.
A plausible reason, which we did not test directly, is that Gaussian sampling produces values outside the observed
range, which a binned scorecard maps to its extreme, sparsely estimated bins; the smooth GAM, also additive, does not
show this problem. The combination
of a step-function model with an off-support sampler is thus the worst case for conditional explanations.

\subsection{Do validation measures agree with the truth?}\label{sec:res-validator}
Choosing, in each portfolio, the model with the highest AUC picks the best-explained model (the one whose
interventional attributions have the smallest median relative error) in 69.4\% of portfolios, and the lowest Brier
score in 66.8\%. Both do far better than the rule ``always choose gradient boosting'' (43.5\%). In head-to-head comparisons the more accurate of two
models is the better-explained one in 88.1\% of portfolios for gradient boosting against the scorecard and 89.1\% for
the GAM against the scorecard, but only in 67.0\% for the GAM against gradient boosting, two models that are nearly
equally accurate and nearly equally well explained. When fidelity is measured by the rank agreement of global
importance or by reason codes instead of the local error, the right-pick rates fall to 27\% and 40--41\% for both the
AUC and the Brier score, because several models then differ little; both still beat the always-boosting rule (15\%
and 8\%).

\begin{figure}[!htbp]\centering
\makebox[\textwidth][c]{\includegraphics[width=7.2in]{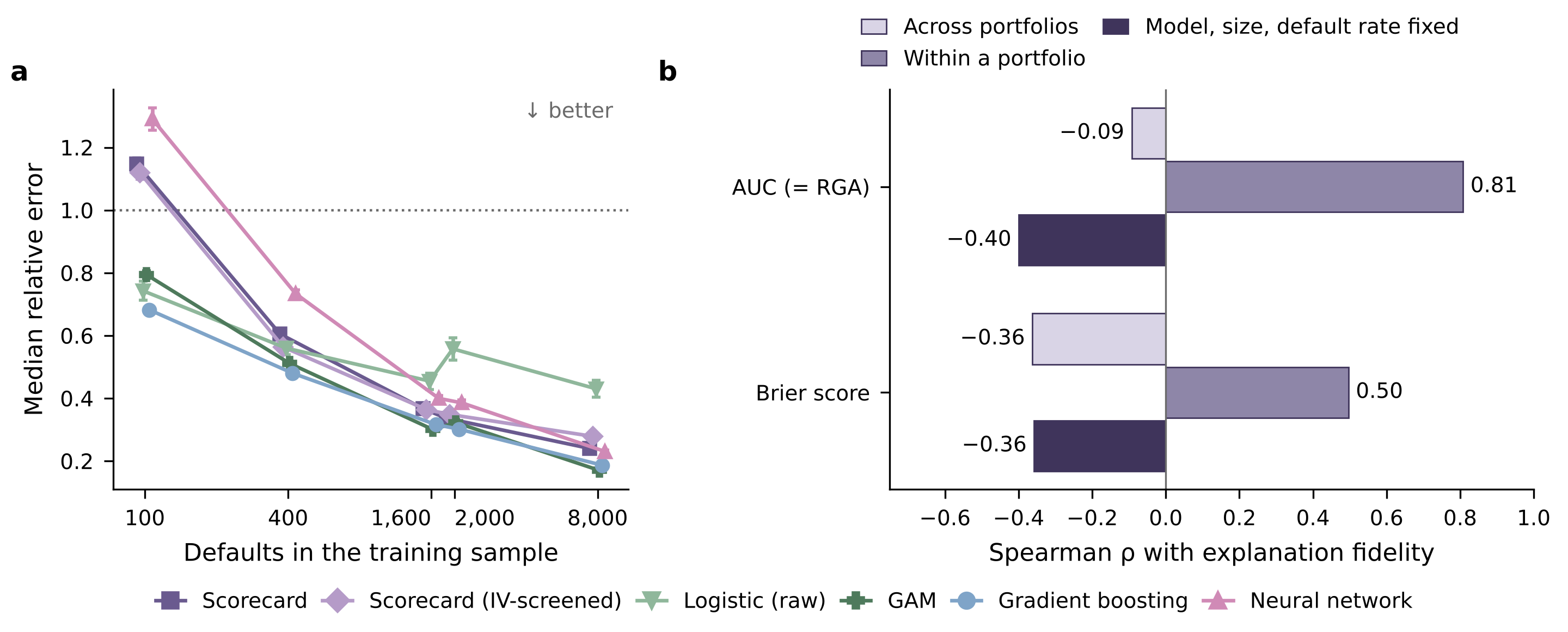}}
\caption{Can a validator tell? (a) Median relative error of interventional SHAP against the truth, by the number of
defaults in the training sample (training size $\times$ default rate); 180 or 360 portfolios per point, 95\% confidence
intervals, logarithmic axis; the dotted line marks the error of reporting zero for every feature. (b) Spearman correlation
between each truth-free measure and explanation fidelity (minus the error) over 9,720 fitted model--portfolio pairs:
across all portfolios, within portfolios (each measure centred on its portfolio mean), and with what a validator knows
held fixed (each measure centred on the mean of its model $\times$ training size $\times$ default-rate cell). The Brier score is sign-flipped so that higher means better.}
\label{fig:val}
\end{figure}

Which number tells a validator whether explanations can be trusted at all? Within a portfolio, the AUC tracks
explanation fidelity closely (Spearman 0.81 after centring each measure on its portfolio mean), ahead of the Brier
score (0.50). Across portfolios, which is the comparison a supervisor makes between banks or a
validator makes between data sets, the picture reverses (Figure~\ref{fig:val}b): the AUC is unrelated to explanation
fidelity ($-0.09$) and the Brier score points the wrong way ($-0.36$, largely because rare defaults lower the Brier score
while making explanations worse). Taken alone, the two truth-free
measures explain only 18.6\% of the variance of the explanation error in a linear model, and they add little to what a
validator already knows without them: the model class and the number of defaults in the training sample (with
their interaction) explain 70.9\%, and adding the AUC and the Brier score raises this only to 73.3\%. With the model, the sample size and the default rate held fixed, the AUC is even negatively related to fidelity
($-0.40$; Brier score $-0.36$). This is because, in our design, the data sets on which models score higher are those
with nonlinear effects and interactions, whose explanations are harder to get right; once the scenario is also
held fixed, the correlation is $-0.05$ for the AUC. With the whole design held fixed
(scenario and $\rho$ as well), the number of defaults and the model explain 76.3\% of the variance, the AUC and the
Brier score add 3.5 points (79.8\%), and the correlations are 0.19 for the AUC and 0.05 for the Brier score. The
strongest single guide
to explanation quality is the number of defaults the model was trained on (Figure~\ref{fig:val}a): with 100
defaults the median relative error is 0.68 for gradient boosting, 0.74 for logistic regression, 0.79 for the GAM and
above 1 for the scorecards and the neural network; with 8,000 defaults it is 0.17--0.28 for every model except
logistic regression (0.43), which keeps the error of its misspecification.

\subsection{Global importance methods}
\begin{figure}[!htbp]\centering
\makebox[\textwidth][c]{\includegraphics[width=7.2in]{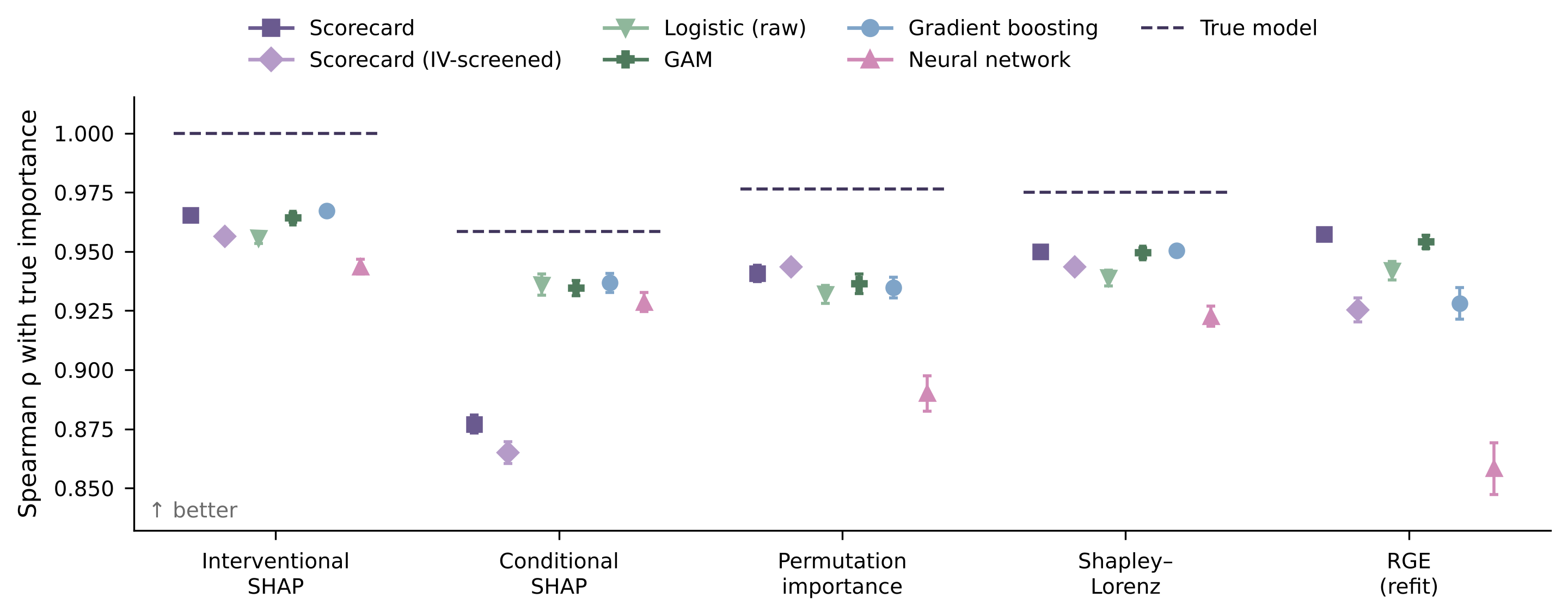}}
\caption{Global importance methods compared at 100,000 training borrowers: rank agreement with the true
interventional (``true to the model'') importance, so conditional SHAP is expected to differ where it credits
proxies. Dashed ticks: the same method applied to the true model (RGE was not computed for the true model; for
interventional SHAP the true model's explanation is the truth itself, so its tick at 1.0 is a reference only).
Means over 540 portfolios; 95\% confidence intervals.}
\label{fig:methods}
\end{figure}

Figure~\ref{fig:methods} shows that global importance methods agree with the truth to a similar degree once the sample
is large. At 100,000 borrowers interventional SHAP reaches rank correlations of 0.94--0.97,
Shapley--Lorenz values 0.92--0.95 and permutation importance 0.89--0.94; applied to the true model, permutation
importance and Shapley--Lorenz values reach 0.98. RGE computed by refitting is as good for the additive models
(0.93--0.96) and gradient boosting (0.93) but weaker for the neural network (0.86), because each refit of a network
without one feature adds its own training noise to the comparison. Conditional SHAP ranks drivers worse against the
interventional truth for the two scorecards (0.86--0.88) than for the other models (0.93--0.94), as expected from
its larger error on step-function models.

\subsection{Rank graduation scores of seven explainers}\label{sec:res-rg}
\begin{figure}[!htbp]\centering
\makebox[\textwidth][c]{\includegraphics[width=7.2in]{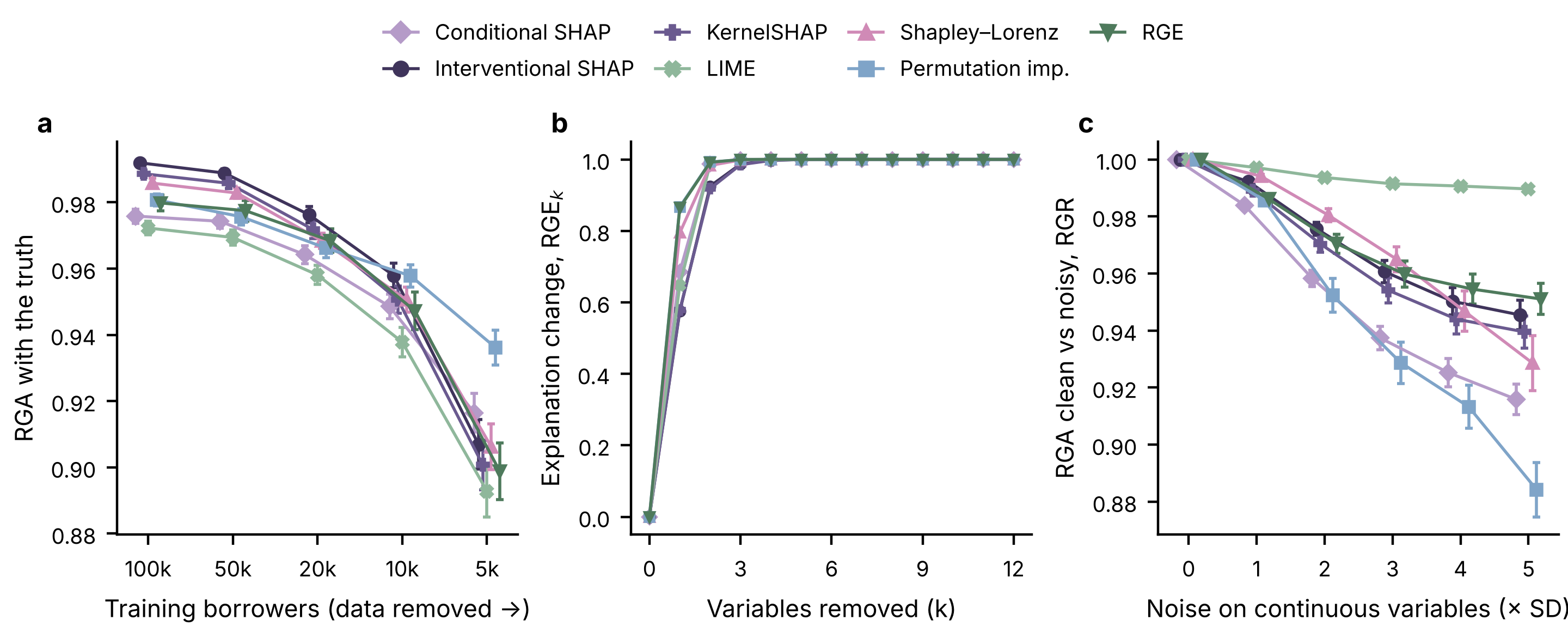}}
\caption{Rank graduation curves of seven explanation methods; 90 portfolios, six fitted models. (a) Fidelity: RGA
between the true and the estimated global importance as the training sample shrinks from 100,000 to 5,000 borrowers;
the area under this curve, over the share of data removed, is AURGA. (b) Concentration: $\min\{1,2\,\mathrm{RGE}_k\}$,
the change in the method's explanation when its own $k$ most important variables are removed (held at their training
means), at 20,000 borrowers; the area is AURGE. (c) Robustness: RGA between the importance on clean inputs and on
inputs with Gaussian noise of $\alpha=1,\dots,5$ times the standard deviation of each continuous feature, at 20,000 borrowers;
the area is AURGR. Means over 540 model--portfolio cases with 95\%
confidence intervals.}
\label{fig:rg}
\end{figure}

Figure~\ref{fig:rg} shows the three rank graduation curves and Table~\ref{tab:rg} their areas.

\emph{Fidelity.} With 100,000 borrowers every method orders the true importances well (RGA 0.97--0.99); as the training
data shrink to 5,000 borrowers, RGA falls to between 0.89 (LIME) and 0.94 (permutation importance;
Figure~\ref{fig:rg}a). Over the whole curve interventional SHAP is the most faithful method (AURGA 0.982), followed by
KernelSHAP (0.979), Shapley--Lorenz values (0.976), permutation importance (0.973), RGE (0.972), conditional SHAP (0.969,
against its own key) and LIME (0.963). Permutation importance loses least fidelity with small samples, and
interventional SHAP leads with ample data. LIME and conditional SHAP are least faithful for the
two scorecards (AURGA 0.93--0.95), whose step functions they approximate by smooth or discretised surrogates.

\emph{Concentration.} Removing a method's own most important variables changes its explanation quickly for every
method: after two removals $\min\{1,2\,\mathrm{RGE}_k\}$ exceeds 0.9 for all of them (Figure~\ref{fig:rg}b). The
methods differ in how much the first one or two removals change: after one removal the score is 0.867 for permutation
importance, 0.865 for RGE and 0.795 for Shapley--Lorenz values, against 0.685 for conditional SHAP, 0.648 for LIME,
0.579 for KernelSHAP and 0.575 for interventional SHAP. AURGE is therefore highest for permutation importance (0.947),
RGE (0.946) and Shapley--Lorenz values (0.940), and lowest for conditional SHAP (0.931), LIME (0.928), interventional
SHAP (0.915) and KernelSHAP (0.915). These are the methods whose explanations are most and least concentrated: the mean
Gini concentration $C(I)$ of the importance shares is 0.67 for permutation importance, 0.59 for Shapley--Lorenz values and 0.56
for RGE, against 0.41--0.44 for the others, and across cases AURGE and $C(I)$ have a Spearman correlation of
0.52. The known truth shows that this extra concentration is not a virtue. The true explanation has a Gini concentration of
0.50 under the interventional key (0.43 under the conditional key), so at 20,000 borrowers permutation importance,
Shapley--Lorenz values and RGE are more concentrated than the truth by 0.17, 0.09 and 0.06 on average (RGE is more concentrated than the truth in four of
the six models), whereas interventional SHAP, KernelSHAP and LIME are less concentrated than the truth. Applied to the
true model, interventional SHAP reproduces the true Gini concentration by construction, whereas permutation importance is 0.20 and
Shapley--Lorenz values 0.13 more concentrated: their excess concentration is a property of what they measure, not of
the fitted model. A more concentrated explanation is more parsimonious, but not more faithful.

\emph{Robustness.} At one standard deviation of noise every explanation is still very stable (mean RGR 0.984--0.997),
but as the noise grows the methods separate (Figure~\ref{fig:rg}c). LIME hardly changes (RGR 0.990 at five standard
deviations; AURGR 0.994), followed by interventional SHAP and Shapley--Lorenz values (AURGR 0.970), RGE (0.969) and
KernelSHAP (0.965), whereas conditional SHAP (0.953) and above all permutation importance (0.944; RGR 0.884 at five
standard deviations) change most. Among the models, the neural network gives the least robust explanations (AURGR
0.917, against 0.967--0.984 for the other five), and the scorecards the most robust (0.981 and 0.984).

The three scores carry largely separate information. Across explainers, models and portfolios, their Spearman
correlations are $-0.13$ (fidelity and concentration), 0.05 (fidelity and robustness) and $-0.02$ (concentration and
robustness); comparing the seven explainers within one model and portfolio, they are $-0.21$, 0.01 and $-0.04$. Fidelity
and concentration thus pull slightly in opposite directions: the methods whose explanations change most when their
top variables are removed are not the ones closest to the truth. The explainer that is best on one score is also best
on their equally weighted combination in 19\% (fidelity), 20--50\% (concentration) and 44\% (robustness) of
cases, the ranges depending on how ties are counted, against 14\% by chance.

\begin{table}[!htbp]\centering\small
\caption{Rank graduation scores of seven explanation methods: mean (standard deviation) over 540 model--portfolio
cases.}
\label{tab:rg}
\begin{tabular}{lccc}
\toprule
Method & AURGA (fidelity) & AURGE (concentration) & AURGR (robustness)\\
\midrule
Interventional SHAP & 0.982 (0.015) & 0.915 (0.023) & 0.970 (0.032)\\
KernelSHAP & 0.979 (0.018) & 0.915 (0.025) & 0.965 (0.037)\\
Shapley--Lorenz values & 0.976 (0.016) & 0.940 (0.019) & 0.970 (0.043)\\
Permutation importance & 0.973 (0.022) & 0.947 (0.016) & 0.944 (0.041)\\
RGE & 0.972 (0.030) & 0.946 (0.016) & 0.969 (0.040)\\
Conditional SHAP & 0.969 (0.022) & 0.931 (0.014) & 0.953 (0.035)\\
LIME & 0.963 (0.026) & 0.928 (0.011) & 0.994 (0.005)\\
\bottomrule
\end{tabular}
\end{table}

\subsection{The efficient frontier}\label{sec:res-frontier}
\begin{figure}[!htbp]\centering
\makebox[\textwidth][c]{\includegraphics[width=7.2in]{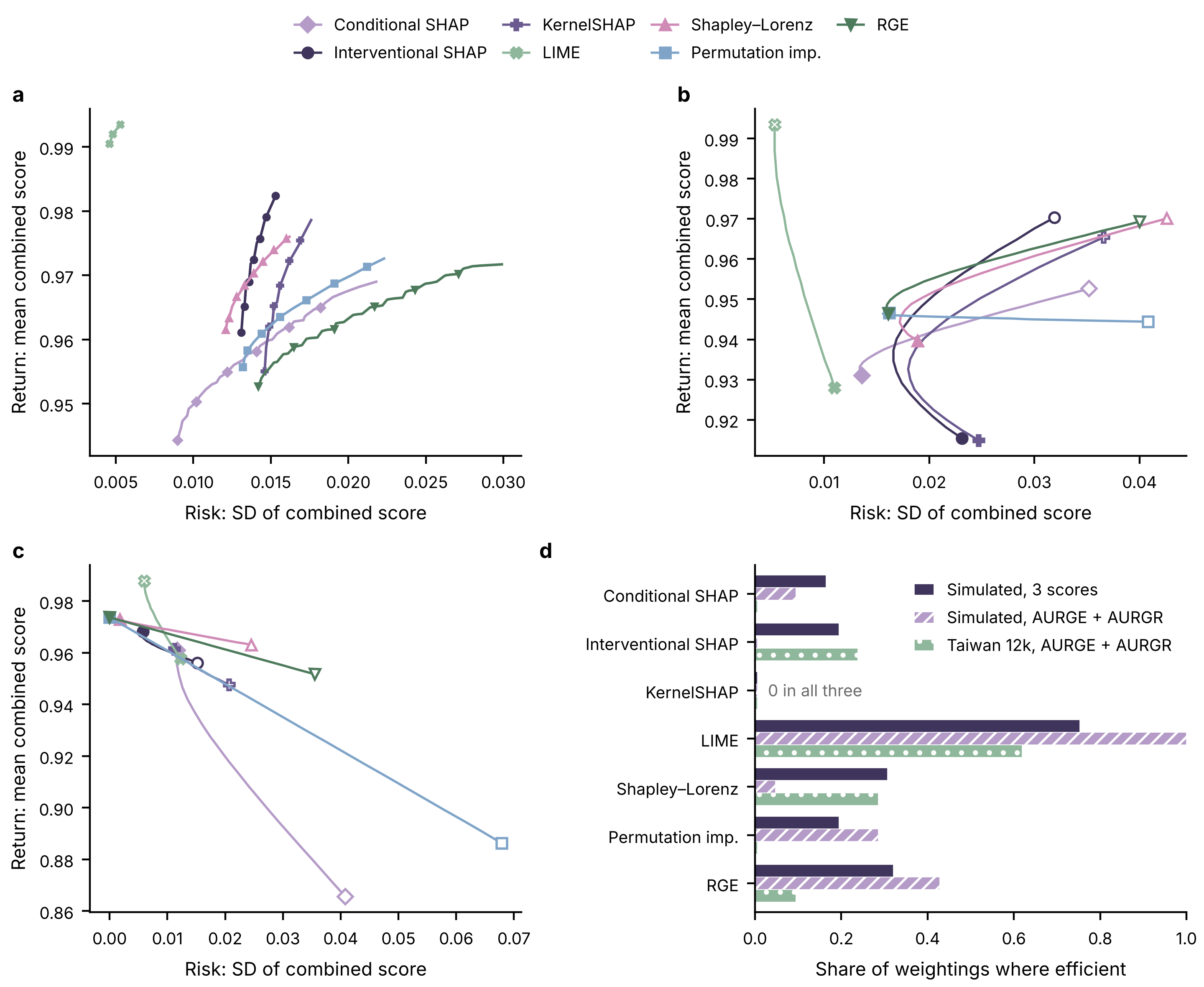}}
\caption{Mean--variance (Markowitz) comparison of the weightings of the rank graduation scores. For each method and
weighting, return is the mean of the combined score and risk its standard deviation, over 540 model--portfolio cases
(a, b) or over 30 fits on the Taiwan data, three models and ten training samples of 12,000 clients (c). (a) Simulated
data, AURGA, AURGE and AURGR: each method's own frontier, the weightings (from 231 on a grid of step
0.05) that no other weighting of the same method improves on in both mean and standard deviation. (b, c)
AURGE and AURGR only (21 weightings): each method's path from all weight on robustness (open marker) to all weight on
concentration (filled marker). (d) Share of weightings at which a method is efficient, that is, no other method has a
higher or equal mean and a lower or equal standard deviation, one of them strictly.}
\label{fig:frontier}
\end{figure}

Fidelity and concentration pull in opposite directions, and robustness, which separates the methods under strong noise, adds a third
direction (Figure~\ref{fig:frontier}; Table~\ref{tab:frontier}). LIME, the most robust method with the lowest risk on robustness, is
efficient for 75\% of the 231 weightings and has the highest mean combined score for 39\%, all with a weight of at
most 0.65 on fidelity. RGE is efficient for 32\% (first for 31\%) and permutation importance for 19\% (first for 6\%),
all with a weight of at least 0.3 and 0.35, respectively, on concentration; Shapley--Lorenz values are efficient for 31\% (first for
10\%), at intermediate weights with a weight of at most 0.3 on robustness; conditional SHAP is efficient for 16\% although it is never first; and
interventional SHAP for 19\% (first for 15\%), all with a weight of at least 0.5 on fidelity. KernelSHAP is dominated
at every weighting. At the corners of the simplex, interventional SHAP has both the highest mean and the lowest
standard deviation when only fidelity counts (0.982, 0.015); when only concentration counts, permutation importance
and RGE have the highest means (0.947 and 0.946) and conditional SHAP and LIME the lowest risk; when only robustness
counts, LIME dominates every other method (0.994, 0.005). With nearly equal weights (0.35, 0.35, 0.30) the means are
close (0.951--0.962), and RGE, Shapley--Lorenz values and LIME are the efficient methods. With concentration and
robustness only, the criteria a validator can measure on a real model, LIME is efficient for every one of the 21
weightings, RGE for 43\%, permutation importance for 29\%, conditional SHAP for 10\% and Shapley--Lorenz values for
5\%, whereas interventional SHAP and KernelSHAP are efficient for none (Figure~\ref{fig:frontier}b,d): without
fidelity, the frontier rewards concentrated explanations and stability, not closeness to the truth.

\emph{Sensitivity to the noise level.} Because the strength of the noise is a choice, we recomputed AURGR and both
frontiers with the noise range cut at 1, 2, 3, 4 and 5 standard deviations, and with the weaker noise of 0.2 to 1
standard deviation (Table~\ref{tab:noise}). The main conclusions do not depend on it: at every noise range KernelSHAP is never
efficient, interventional SHAP is efficient for 17--21\% of the 231 weightings (mostly those that give fidelity a large weight: all at least 0.5 in the main analysis, and 37 of 49 with the weakest
noise), LIME is efficient for all 21 weightings of concentration and robustness, and on the Taiwan data LIME leads the
frontier (43--62\% of the weightings with 12,000 clients, 48--67\% with 2,000) while permutation importance and conditional SHAP are never efficient.
What does depend on the noise is how the remaining weightings are shared. As the noise grows and robustness separates
the methods more (the spread of mean AURGR rises from 0.005 to 0.049), LIME becomes efficient for more weightings of
the three scores (39\% with 0.2--1 standard deviation, 75\% with 0--5, the main analysis), at the expense of Shapley--Lorenz values
(61\% to 31\%), conditional SHAP (44\% to 16\%) and permutation importance (35\% to 19\%); RGE varies between 4\% and
32\%. The noise level thus decides how much robustness can differentiate the methods, and should be reported with the
frontier.

\emph{Cost.} The explainers also differ in cost (mean wall-clock time per fitted model on one desktop PC, indicative only): permutation importance took 0.13~s, conditional SHAP 0.54~s, LIME 1.1~s, interventional SHAP 1.6~s (exact and
almost instantaneous for the additive models), Shapley--Lorenz values 2.1~s, KernelSHAP 2.6~s and RGE 3.7~s, because it
refits the model once per feature.

\section{Results: real data}\label{sec:real}
On real portfolios the truth is unknown, so explanations cannot be compared with the ground truth. What a validator can measure is how much
the explanations would change if the bank had drawn a different sample of the same size. We illustrate this on the
public credit-card default data of \citet{yeh2009} (30,000 clients of a Taiwanese bank, 22\% of whom defaulted in the
following month; UCI Machine Learning Repository). We use the 19 credit-behaviour characteristics (credit limit, six
months of repayment status, bill amounts and payment amounts) and leave out sex, marital status, age and education,
which a lender could not give as reasons for a decline. A stratified set of 6,000 clients is held out for testing.
From the other 24,000 we draw, for each of four training sizes (500, 2,000, 6,000 and 12,000 clients, that is about
110, 440, 1,330 and 2,650 defaults), ten pairs of non-overlapping samples. The scorecard, the GAM and gradient
boosting are fitted on each sample, configured as in the simulation, and explained by interventional SHAP on the
same 1,000 test clients; declined clients are the 20\% of these with the highest mean predicted risk of the two fits
of a pair.

\begin{figure}[!htbp]\centering
\makebox[\textwidth][c]{\includegraphics[width=7.2in]{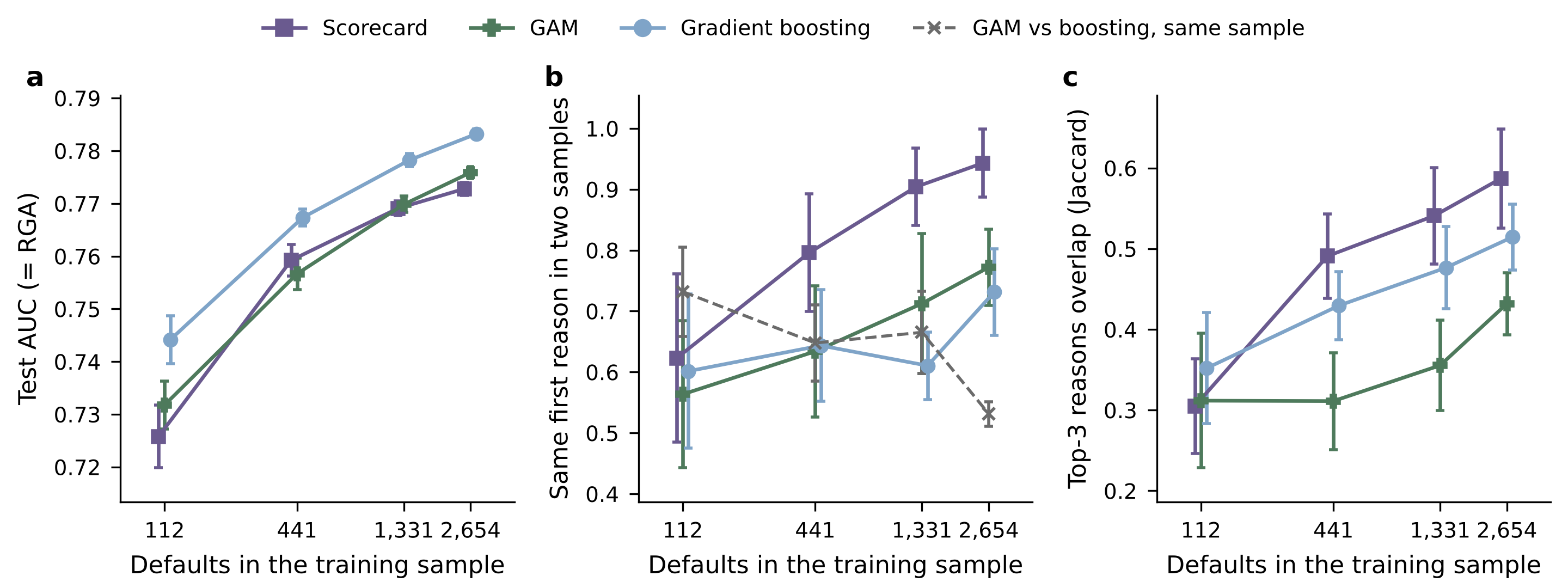}}
\caption{Real data (Taiwan credit-card defaults; \citealp{yeh2009}). Ten pairs of non-overlapping training samples at
each size; x axis: mean number of defaults in a training sample (logarithmic). (a) Test AUC on 6,000 held-out
clients (20 fits per point). (b) Share of declined clients (top 20\% of 1,000 explained clients by predicted risk)
whose main reason for decline is the same in the two fits of a pair; dashed: the GAM and gradient boosting fitted
on the same sample. (c) Jaccard overlap of the two fits' top three reasons for declined clients. Means over 10 pairs;
95\% confidence intervals.}
\label{fig:real}
\end{figure}

The pattern seen with the simulated data reappears (Figure~\ref{fig:real}). The test AUC rises from 0.73--0.74 with about 110
defaults to 0.77--0.78 with 2,650, but much of that gain is made by 1,330 defaults. The reasons keep changing for
longer. Two independent samples of 500 clients give the same main reason to only 56--62\% of declined clients; with
12,000 clients, to 77\% (GAM), 73\% (gradient boosting) and 94\% (scorecard). The full list of three reasons agrees
less: its Jaccard overlap between the two samples rises only from 0.31--0.35 to 0.43--0.59. The rigid scorecard gives
the most stable reasons, as in the simulation, where stable did not mean right. Model choice matters as much as the
sample: the GAM and gradient boosting, fitted on the same sample and nearly equally accurate, give the same main
reason to only 53--73\% of declined clients, and their agreement does not rise with more data (53\% at 12,000 clients).
A validator who sees an AUC of 0.77 on such a portfolio therefore cannot conclude that its reasons for decline are
settled; reporting the number of defaults together with the agreement of reasons across resamples and across
candidate models shows directly how far they can be trusted.

On real data the truth is unknown, so fidelity (AURGA) cannot be measured, but concentration and robustness can
(Table~\ref{tab:taiwan}; Figure~\ref{fig:frontier}c). We computed them for the same three models, fitted on ten training samples of
2,000 and of 12,000 clients, as in the simulation: each method's top variables removed in its own order and the
clients explained again, and noise on the 13 continuous characteristics (credit limit, bill amounts and payment
amounts; the six repayment-status codes left unchanged). With 12,000 clients, AURGE is highest for permutation
importance and RGE (both 0.974) and Shapley--Lorenz values (0.973), followed by interventional SHAP (0.968),
KernelSHAP (0.962), conditional SHAP (0.961) and LIME (0.958); the order is similar with 2,000 clients. Robustness is
highest for LIME (AURGR 0.988), followed by Shapley--Lorenz values (0.963), interventional SHAP (0.956), RGE (0.952) and
KernelSHAP (0.948), and lowest for permutation importance (0.886) and conditional SHAP (0.866). On the
frontier of concentration and robustness with 12,000 clients, LIME is efficient for 62\% of the 21 weightings,
Shapley--Lorenz values for 29\%, interventional SHAP for 24\% and RGE for 10\%, and the other three methods for none;
with 2,000 clients, LIME for 67\%, Shapley--Lorenz values and RGE for 19\% each and interventional SHAP for 10\%. As
in the simulation, the truth-free criteria favour concentrated and stable explanations; permutation importance, which
ties for the highest concentration, drops out because its explanation is among the least robust to noise. 

\section{Discussion}
\subsection{Which explanation method should a validator use?}
No method wins on every criterion, and no single criterion identifies the best method. Fidelity, concentration and
robustness carry largely separate information, and fidelity and concentration even pull in opposite directions; this is why we combine them, and why we compare all weightings by an
efficient frontier instead of fixing one. The frontier depends on the weight given to each criterion. When fidelity to
the truth weighs most, interventional SHAP is the method to choose: it has the highest fidelity and is efficient for 19\% of
the weightings, all of them giving fidelity a weight of at least 0.5. When concentration weighs most, permutation importance, RGE and
Shapley--Lorenz values lead, because their explanations concentrate importance on a few variables and change most when
those are removed; but the known truth shows that all three are more concentrated than the true explanation at the
size where concentration is measured, so a high concentration score largely measures how strongly a method overstates how
few variables matter. When robustness weighs most, LIME leads clearly: under noise of up to five standard deviations
its ranking of the variables hardly changes, whereas those of permutation importance and conditional SHAP change most,
and LIME is efficient for three quarters of all weightings. KernelSHAP is dominated at every weighting. On real data, where only concentration
and robustness can be measured, LIME and Shapley--Lorenz values lead the frontier. The weighting is a choice of the user---a supervisor
may weigh robustness most, a lender explaining decisions to applicants may weigh concentration more---and the
frontier shows which methods are worth considering for any such choice. When available, the known-truth benchmark shows what
each criterion rewards. In the terms of \citet{herrera2025}, the frontier makes the choice of an explanation method auditable: it shows which methods are dominated under any weighting and how the choice depends on the weights. Within the SHAP family the choice depends on the question and the sample. Interventional SHAP is the best default choice: it is
exact for additive models and gradient boosting, and is the most faithful method (AURGA 0.982; rank
correlation with the true importance 0.94--0.97 at 100,000 borrowers). Its weakness is noise with small samples, where it spreads importance onto weak and null features. Where
no exact algorithm exists, KernelSHAP is a close substitute in fidelity, at a higher cost, although it is never efficient. Conditional SHAP should be chosen when the
question is about the data rather than the model, with the caveats on its Gaussian approximation given above. LIME is
cheap and by far the most robust to input noise, but it is the least faithful method and gains least from more data. Permutation importance is the cheapest and ranks drivers best with 5,000 borrowers, but it
exaggerates concentration by construction, so its importance shares should not be read as the relative weight of each
driver. Shapley--Lorenz values (in the
masking variant used here, which does not refit the model) and RGE answer a different question, how much each feature
contributes to the model's ranking ability; both are more concentrated than the true explanation. Concentration (AURGE)
should never be read alone: on its own it rewards the explainers that most
overstate how few characteristics drive default.

\subsection{Implications for model validation}
Several practical lessons follow. First, a Shapley-based explanation is only as good as the model and the sample: with
5,000 borrowers or a 2\% default rate, feature rankings are noisy and borrower-level attributions carry median errors of
about 50\% or more, even for models with respectable AUCs. Validators should report the number of defaults behind a model
alongside any explanation. Second, explanations are most faithful when the model's structure matches the truth.
A transparent GAM was as accurate as gradient boosting and gave declined applicants the true main reason most often;
a linear model is best explained only when the true effects are nearly linear. For exact explainers this is partly
by construction---a correctly specified model converges to the true function, and so do its Shapley values---but it
shows that the transparent GAM, which was not told the true form, gets close to it. Third, the choice between interventional and
conditional Shapley values is not a technicality: the same 12\% share on a look-alike feature is correct under one
definition and an error under the other, so model documentation should state which question its explanations
answer. Fourth, the practitioner's Gaussian conditional explainer has a sizeable error floor on non-Gaussian credit
data and performed worst of all on binned scorecards in our design; validators should check it carefully before
using it to produce adverse-action reasons for a WoE scorecard.
Fifth, when choosing among candidate models for one portfolio, the most accurate model is usually the best explained
when fidelity is judged by borrower-level attributions (69\% of portfolios, against 44\% for a fixed choice of
gradient boosting), though less clearly by other fidelity measures. But across data sets, once the model class and
the number of defaults are known, accuracy does not tell a validator whether explanations can be trusted, and
robustness to input noise is nearly unrelated to fidelity (Spearman correlation 0.05). The explainability pillar of frameworks such as SAFE AI
\citep{babaei2025,giudici2026safe} could usefully report the number of defaults and the sample-size sensitivity of
reason codes. In addition, for a binary default outcome RGA coincides with the AUC, so its added value lies in RGE and in
continuous targets such as loss given default. Information-value screening, finally, is a double-edged tool: it
removed the noise feature in most portfolios but also dropped weak true drivers, reducing sign recovery to 92\%.

\subsection{Limitations}\label{sec:limits}
The simulation is stylised: twelve characteristics, a Gaussian copula and pairwise interactions only, chosen so that
the truth can be computed exactly; real portfolios have more features, missing values, reject-inference bias and drift,
and the real-data illustration uses a single public portfolio. The seven-explainer comparison rests on 90 of the 1,620
portfolios, with concentration and robustness measured at 20,000 borrowers. Variables are removed for AURGE by holding
them at their training means rather than by refitting the model. Robustness uses Gaussian noise on the continuous
features only; the main conclusions hold for every noise level we tried, but the shares on the frontier depend on its
strength, and other perturbations may rank the methods differently. The three scores share one scale, but their spreads
across methods differ, so a nominal weight does not give a criterion an equal influence on the ranking. The risk on the frontier is the variability across
the models and portfolios of our design, so it depends on that design. KernelSHAP and LIME were run with one setting
each, and the neural network was tuned over a small grid. The conditional truth is a Monte Carlo estimate, which bounds
how precisely a conditional explanation can be graded, and reasons for decline use a single cut-off and the
average-borrower baseline. Finally, we did not assess how well explanations recover the shape of each effect, which we
leave to future work.

\section{Conclusions}
An explanation method cannot be judged on a single criterion. We proposed a multi-criteria evaluation that measures
fidelity, concentration and robustness on a common rank-based scale, as areas under rank graduation curves, and compares
every weighting of the three by a mean--variance efficient frontier. The proposal has three main advantages. Because the criteria
share one scale, they can be fused into one score. Because the frontier covers all weightings, no weighting has to be
fixed in advance: a supervisor who weighs robustness most, or a lender who weighs concentration more, can
read off which methods are worth considering and which are dominated for that choice, and how the choice changes with
the weights. And when a known truth is available, as in our benchmark, fidelity can be measured, which shows what the
truth-free criteria reward.

Applied to credit scoring, the evaluation shows that the three criteria are only weakly related, with fidelity and
concentration pulling in opposite directions. Interventional SHAP is the method to choose when fidelity weighs most;
permutation importance, RGE and Shapley--Lorenz values when concentration weighs most; and LIME when robustness weighs
most, whereas KernelSHAP is never efficient. These conclusions hold for noise of 0.2 to 5 standard deviations, although
the share of weightings at which LIME is efficient grows with the noise. The results also show that Shapley explanations of credit-risk
models recover the main drivers and their direction reliably when data are plentiful, but that borrower-level
attributions and reasons for decline are much less reliable when samples are small or defaults rare; that explanations
are most faithful for the model whose structure matches the truth, with a transparent GAM matching gradient boosting in
accuracy while giving declined applicants the true main reason most often; and that credit placed on look-alike features
is an error or a correct answer depending on whether explanations are meant to be true to the model or to the data.
Model validation should therefore report the number of defaults, the Shapley definition used and the sample-size
sensitivity of reason codes, and benchmark explanation methods on all criteria together.

\section*{Data and code availability}
The simulated data are generated by the code; the credit-card data of \citet{yeh2009} are publicly available from
the UCI Machine Learning Repository. The code, the configuration files and the summary tables that reproduce every result,
including the simulations, are available on GitHub (\url{https://github.com/borjkhani/xai-known-truth}); an archived
release with a DOI will be deposited on Zenodo upon publication.

\section*{Use of AI tools}
AI tools were used in preparing the manuscript, specifically for the literature search, for checking the code and for improving the writing.

\section*{Declaration of competing interest}
The authors declare no competing interests.

\section*{Funding}
This research received no external funding.

\bibliographystyle{apalike}
\bibliography{refs}

\appendix
\section{Supporting tables}\label{app:tables}
\setcounter{table}{0}\renewcommand{\thetable}{A\arabic{table}}\renewcommand{\theHtable}{A\arabic{table}}
Table~\ref{tab:frontier} gives the shares of weightings behind Figure~\ref{fig:frontier}d,
Table~\ref{tab:noise} the sensitivity of the frontier to the noise level used for robustness, and
Table~\ref{tab:taiwan} the concentration and robustness scores on the Taiwan data.

\begin{table}[!htbp]\centering\footnotesize\setlength{\tabcolsep}{4pt}
\caption{Efficient frontier: share of weightings (\%) at which each method is efficient (eff.) and has the highest mean combined score (first). Simulated data: 540 model--portfolio cases; Taiwan data: 30 fits (three models, ten training samples).}\label{tab:frontier}
\begin{tabular}{lcccccccc}\toprule
 & \multicolumn{2}{c}{Simulated} & \multicolumn{2}{c}{Simulated} & \multicolumn{2}{c}{Taiwan, 12,000} & \multicolumn{2}{c}{Taiwan, 2,000}\\
 & \multicolumn{2}{c}{3 scores} & \multicolumn{2}{c}{2 scores} & \multicolumn{2}{c}{2 scores} & \multicolumn{2}{c}{2 scores}\\
\cmidrule(lr){2-3}\cmidrule(lr){4-5}\cmidrule(lr){6-7}\cmidrule(lr){8-9}
Method & eff. & first & eff. & first & eff. & first & eff. & first\\\midrule
Interventional SHAP & 19 & 15 & 0 & 0 & 24 & 0 & 10 & 0\\
KernelSHAP & 0 & 0 & 0 & 0 & 0 & 0 & 0 & 0\\
Shapley--Lorenz values & 31 & 10 & 5 & 0 & 29 & 29 & 19 & 19\\
Permutation importance & 19 & 6 & 29 & 5 & 0 & 0 & 0 & 0\\
RGE & 32 & 31 & 43 & 38 & 10 & 10 & 19 & 14\\
Conditional SHAP & 16 & 0 & 10 & 0 & 0 & 0 & 0 & 0\\
LIME & 75 & 39 & 100 & 57 & 62 & 62 & 67 & 67\\
\bottomrule
\end{tabular}
\par\smallskip\footnotesize 3 scores: AURGA, AURGE and AURGR, 231 weightings; 2 scores: AURGE and AURGR, 21 weightings.
\end{table}

\begin{table}[!htbp]\centering\footnotesize\setlength{\tabcolsep}{2.2pt}
\caption{Sensitivity of the frontier to the noise level used for robustness: share of weightings (\%) at which each method is efficient, by the range of the noise (in standard deviations) over which AURGR is computed. The last row gives the spread of the methods' mean AURGR (maximum minus minimum). 0.2--1: noise of 0.2, 0.4, \dots, 1 standard deviation; 0--$k$: noise of 1, \dots, $k$ standard deviations; the main analysis uses 0--5.}\label{tab:noise}
\begin{tabular}{lcccccccccccc}\toprule
 & \multicolumn{6}{c}{Simulated, 3 scores} & \multicolumn{6}{c}{Taiwan, 12,000 clients, 2 scores}\\
\cmidrule(lr){2-7}\cmidrule(lr){8-13}
Noise range & 0.2--1 & 0--1 & 0--2 & 0--3 & 0--4 & 0--5 & 0.2--1 & 0--1 & 0--2 & 0--3 & 0--4 & 0--5\\\midrule
Interventional SHAP & 21 & 21 & 18 & 17 & 19 & 19 & 29 & 38 & 38 & 33 & 29 & 24\\
KernelSHAP & 0 & 0 & 0 & 0 & 0 & 0 & 0 & 0 & 0 & 0 & 0 & 0\\
Shapley--Lorenz values & 61 & 62 & 69 & 60 & 41 & 31 & 33 & 38 & 33 & 33 & 33 & 29\\
Permutation importance & 35 & 42 & 22 & 19 & 18 & 19 & 0 & 0 & 0 & 0 & 0 & 0\\
RGE & 22 & 4 & 23 & 26 & 29 & 32 & 19 & 29 & 14 & 14 & 10 & 10\\
Conditional SHAP & 44 & 38 & 25 & 19 & 17 & 16 & 0 & 0 & 0 & 0 & 0 & 0\\
LIME & 39 & 42 & 55 & 66 & 72 & 75 & 52 & 43 & 57 & 62 & 62 & 62\\
\midrule Spread of mean AURGR & 0.005 & 0.007 & 0.016 & 0.028 & 0.039 & 0.049 & 0.084 & 0.055 & 0.084 & 0.092 & 0.107 & 0.122\\
\bottomrule
\end{tabular}
\end{table}

\begin{table}[!htbp]\centering\small
\caption{Concentration and robustness on the Taiwan credit-card data: mean (standard deviation) over 30 fits (scorecard, GAM and gradient boosting; ten training samples).}\label{tab:taiwan}
\begin{tabular}{lcccc}\toprule
 & \multicolumn{2}{c}{2,000 clients} & \multicolumn{2}{c}{12,000 clients}\\\cmidrule(lr){2-3}\cmidrule(lr){4-5}
Method & AURGE & AURGR & AURGE & AURGR\\\midrule
Interventional SHAP & 0.963 (0.010) & 0.952 (0.028) & 0.968 (0.006) & 0.956 (0.015)\\
KernelSHAP & 0.957 (0.014) & 0.940 (0.035) & 0.962 (0.011) & 0.948 (0.021)\\
Shapley--Lorenz values & 0.969 (0.007) & 0.957 (0.029) & 0.973 (0.002) & 0.963 (0.025)\\
Permutation importance & 0.971 (0.005) & 0.874 (0.088) & 0.974 (0.000) & 0.886 (0.068)\\
RGE & 0.974 (0.000) & 0.929 (0.042) & 0.974 (0.000) & 0.952 (0.035)\\
Conditional SHAP & 0.956 (0.010) & 0.877 (0.033) & 0.961 (0.012) & 0.866 (0.041)\\
LIME & 0.954 (0.013) & 0.985 (0.015) & 0.958 (0.012) & 0.988 (0.006)\\
\bottomrule
\end{tabular}
\end{table}

\end{document}